\PassOptionsToPackage{table}{xcolor}
\documentclass[11pt, a4paper, logo, two column]{craftjarvis}
\usepackage{times}

\definecolor{craftjarviscolor}{RGB}{100,72,247}
\renewcommand{\paragraph}[1]{\noindent\textbf{#1}}
\usepackage{tcolorbox}
\usepackage{hyperref}
\usepackage{url}
\usepackage{graphicx}
\usepackage{algorithm}
\usepackage{algorithmic}
\usepackage{booktabs}
\usepackage{tabularx}
\usepackage{multirow}
\usepackage{enumitem}
\usepackage[table]{xcolor}
\tcbuselibrary{breakable}

\newtcolorbox[
    list inside=prompt,
    auto counter,
    number within=section
]{prompt}[1][]{
    breakable,               
    width=\columnwidth,
    colbacktitle=black!60,
    coltitle=white,
    fontupper=\footnotesize,
    boxsep=5pt,
    left=0pt,
    right=0pt,
    top=0pt,
    bottom=0pt,
    boxrule=1pt,
    before skip=6pt,          
    after skip=6pt,           
    #1
}

\usepackage[authoryear,sort&compress,round]{natbib}
\title{CoGrow: Agentic Co-Evolution for Mastering Long-Horizon Tasks}
\hypersetup{pdftitle={CoGrow: Collaborative Planner-Controller Evolution through Closed-Loop Execution},
pdfauthor={Kaichen He, Siyuan Cao, Zihao Wang, Yitao Liang, Zilong Zheng, Yiwu Zhong}}
\reportnumber{}
\renewcommand{\today}{Dec 2026}

\renewcommand{\Affilfont}{\fontsize{9pt}{13pt}\selectfont}

\author[1]{\href{https://openreview.net/profile?id=~Kaichen_He1}{\textcolor{black}{Kaichen~He}}}
\author[1]{\href{https://openreview.net/profile?id=~Siyuan_Cao6}{\textcolor{black}{Siyuan~Cao}}}
\author[1]{\href{https://openreview.net/profile?id=~Zihao_Wang23}{\textcolor{black}{Zihao~Wang}}}
\author[1]{\href{https://openreview.net/profile?id=~Yitao_Liang1}{\textcolor{black}{Yitao~Liang}}}
\author[2]{\href{https://openreview.net/profile?id=~Zilong_Zheng1}{\textcolor{black}{Zilong~Zheng}}}
\author[1]{\href{https://openreview.net/profile?id=~Yiwu_Zhong1}{\textcolor{black}{Yiwu~Zhong}}}

\affil[1]{School of Intelligence Science and Technology, State Key Laboratory of General AI, PKU}
\affil[2]{\href{https://www.bigai.ai}{\textcolor{black}{Beijing Institute for General Artificial Intelligence}}, China}

\begin{abstract}
To solve long-horizon tasks, agentic approaches often leverage a high-level
planner powered by a large pretrained model. The planner
decomposes a task into skills and invokes low-level
controllers to execute them. These controllers can be
specialized deep models, code programs, or tools.
However, the planner's skill decomposition may not match
the capabilities of its controllers.
Coarse skills can be difficult to learn, while overly fine skills increase
planning difficulty. To this end, we introduce CoGrow, a self-evolving framework that
collaboratively evolves the planner and controller through closed-loop task execution.
Specifically, the planner is formulated as an executable harness that uses a large
pretrained model to organize skills, while the controller is an action
policy that follows skill instructions generated by the planner.
CoGrow leverages execution 
feedback to identify bottleneck stages and improves
the controllers through targeted online reinforcement learning. When local
learning plateaus and failures persist, the planner's harness is refined,
and the affected controllers learn the new skills. This process allows the planner and the controller to adapt to each other and collaboratively evolve. Across long-horizon tasks on a wide spectrum of environments including Minecraft, Craftax and RoboCasa, CoGrow
achieves relative gains of 9.3\%, 76.9\%, and 21.4\%, respectively, against
the strongest baselines. 
We hope that our work can provide a solid step towards agentic solutions where coding agent is evolved together with parametric network learning.
The project page is available at \mbox{\href{https://github.com/PKU-VaLuE-Lab/CoGrow}{github.com/PKU-VaLuE-Lab/CoGrow}}.
\end{abstract}

\let\templateabstract\abscontent
\renewcommand{\abscontent}{%
    \begingroup
        \linespread{1.08}\selectfont
        \templateabstract\par
    \endgroup
    \vspace{22pt}%

    \noindent\begin{minipage}{\textwidth}
        \centering
        \includegraphics[width=0.99\linewidth]{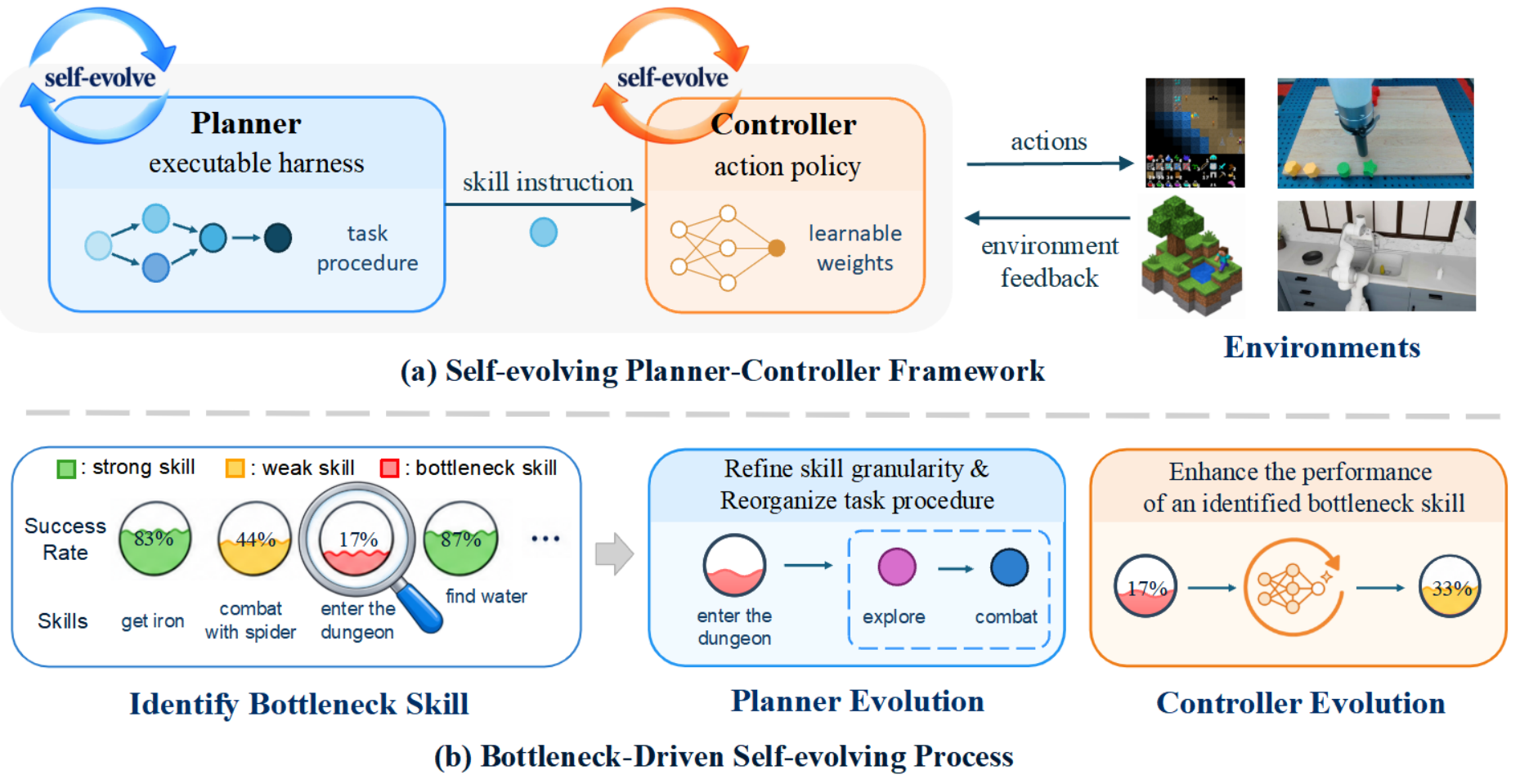}\par
        \vspace{4pt}%
        \captionof{figure}{%
            \textbf{Co-evolution of CoGrow.}
            (a) The planner harness and controller policy co-evolve
            through interaction with the environment
            (e.g., games, embodied manipulation simulation).
            (b) Execution bottlenecks guide the evolution of task
            procedures in the planner and the evolution of network weights
            in the controller.%
        }
        \label{fig:structure}
    \end{minipage}\par
    \vspace{12pt}%
}

\begin{document}
\maketitle

\section{Introduction}

Long-horizon tasks have attracted growing interest~\citep{minerl,minedojo,mcu,craftax}.
They remain difficult since the task rewards are sparse and a single failure at a stage can result in the failure of the entire task.
Recent advances in computer-use agents~\citep{agents2},
model-use agents~\citep{hugginggpt}, and
robot-use agents~\citep{openrua,thea,harnessvla}
have demonstrated how large pretrained models can solve complex tasks
by organizing and invoking specialized models, programs, and tools.
This approach commonly takes the form of a
hierarchical architecture with a high-level \textbf{planner} and low-level
\textbf{controllers}~\citep{deps,jarvis1,openha}.
The planner leverages observations and memory to track progress, organize
subgoals, and decide what to do next by proposing \textbf{skills}.
Each controller can be a learned action policy, an executable program,
or an existing tool. It focuses on its corresponding skill assigned by the planner, without caring about the execution of other stages.
Such functionality division combines long-horizon reasoning with efficient local control.

However, reliable long-horizon execution remains challenging. Existing approaches often focus on improving planning with a fixed set of controllers~\citep{deps,jarvis1,openha,crossha}
or on training controllers for predefined skills~\citep{rocket1,steve1}.
For example, some planning methods use failure feedback to revise plans while keeping the underlying control
policies fixed~\citep{deps,xenon}. Other work such as agent workflows instead uses the skills pre-defined by the planner to guide the controllers~\citep{deps,jarvis1,optimus1}. 
In short, these approaches typically do not update the planner and controllers
collaboratively, and thus their updates leave a mismatch between planning
requirements and controller capabilities. A coarse skill proposed by the planner may involve
several behaviors that a controller struggles to learn, while an overly
fine decomposition requires the planner to organize more steps and manage
more transitions~\citep{skillopt}. This mismatch limits the capability of agents to complete the task. Therefore, improving either side alone is insufficient.
The planner should adjust the task procedure~\citep{zhong2023learning,Goalstep2023} and skill granularity
\textbf{in respect to} controller capabilities, while controllers should learn to execute
the skills \textbf{newly defined} by the planner.

To this end, we introduce \textbf{CoGrow}, a framework for
collaborative planner-controller evolution through closed-loop
execution. As shown in Fig.~\ref{fig:structure}, the planner focuses on an executable harness that specifies skill goals, execution order,
and conditional routing.
The controller is a learnable action policy that maps observations
and skill instructions to environment actions.
Our key idea is to \textbf{collaboratively evolve the execution harness and
controller weights around the bottleneck stages which hinder the task completion}.

Specifically, CoGrow starts by attempting the task and identifying a bottleneck skill that limits successful completion. It first improves the controllers for these stages through targeted reinforcement learning. If learning stalls and failures persist, the planner starts to refine the task procedure organized by skills, thereby making the task more manageable.
After that, the controllers then learn to execute the newly revised skills and improve such execution based on the feedback of environments. In our method, we design the executable harness of the planner as a tree composed of skills. Inspired by ~\citet{pei2013taog}, it supports sequential decomposition (SeqAnd) and conditional routing (Xor)
, guided by the execution feedback. 
For controllers, we adopt PPO to train the network weights on the fly. 
Overall, \textbf{such recurring interaction allows the capabilities of the planner and the controller to evolve collaboratively and align to each other}.

We evaluate CoGrow on a wide spectrum of environments: the open-world Minecraft environment, long-horizon Craftax
goals, and embodied tasks in RoboCasa. 
On Minecraft, CoGrow improves the average success over the strongest evaluated baseline by \textbf{9.3\%} with a pretrained controller. Further, when training the controllers from scratch, our method outperforms the baselines by \textbf{76.9\%} on 4 Craftax goals. On robotic tasks in RoboCasa, CoGrow achieves relative gains of \textbf{21.4\%}.  
Further, ablation and case studies demonstrate the efficacy of our design in collaborative evolution for long-horizon tasks.

Our contributions are summarized as follows:
\begin{itemize}[leftmargin=1.2em, topsep=2pt]
    \item We propose CoGrow, a framework for agentic co-evolution
in which the planner and controllers adapt to each other
through closed-loop execution.
    \item The key innovation lies in the bottleneck-guided mechanism during co-evolution. It recursively enhances the controllers at the execution bottlenecks and revises the skill tree when local enhancement stalls, enabling the planner and controller to adapt to each other.
    \item We evaluate the framework in a wide spectrum of environments including Minecraft, Craftax, and RoboCasa. Ablations further examine how skill organization and targeted controller learning contribute to task success.
\end{itemize}

\section{Related Work}
\label{sec:related_work}

\subsection{Skill Organization in Hierarchical Agents}

Skills connect high-level planning to low-level control. In hierarchical
reinforcement learning, goals, options, and manager--worker policies
organize decisions across time scales~\citep{feudal,bacon2017option,hiro,nasiriany2019planning}.
Planning-based agents make this organization explicit by composing skills
through symbolic operators with preconditions and
effects~\citep{peorl,league,text2motion,plan4mc}.
CoGrow's skill tree draws on two familiar structural ideas, decomposition
and branching. In visual understanding, stochastic grammars represent
part--whole relations and alternative compositions~\citep{zhu2021stochastic},
including alternative action sequences for event parsing and intent
prediction~\citep{pei2013taog}. In embodied control, Behavior Trees use Sequence and Fallback nodes to encode execution order and alternatives~\citep{iovino2022btsurvey}.

Recent embodied agents use pretrained language
models~\citep{llama,chatgpt,qwen3,claude4} and vision-language
models~\citep{gpt-4,qwen2vl,gemini,seed15vl} to decide which skills to
execute. Planners use task instructions and environmental affordances to
propose subgoals or select skills~\citep{huang2022language,progprompt,saycan,deps},
compose perception and control APIs into programs~\citep{codeaspolicies,voyager},
or generate and revise Behavior Trees~\citep{zhou2024llmbt,zhang2025codebt}.
Observations, execution feedback, and memory also allow agents to revise a
plan as a task unfolds~\citep{react,innermonologue,jarvis1}. XENON, for
example, uses experience to adjust dependency knowledge and action
memory~\citep{xenon}. Such planning updates can change the order or choice
of skills while keeping the policies fixed. 

On the control side, goal-conditioned policies learn to carry out specified
skills~\citep{rocket1,steve1}. Other approaches improve execution through
semantic action hierarchies~\citep{rt2,rth,pi05,jarvisvla}, generalist
robot policies~\citep{groot,pgt}, and learned world models~\citep{dreamerv3}.
Work on planner--controller coordination further studies what controllers
observe and remember, when skills terminate, and how agents select
controllers or action levels~\citep{what_matters,openha,crossha,deepha}.
These choices matter because the planner's decomposition determines what
each controller must learn. A coarse skill can exceed a controller's
capabilities, while splitting it into finer skills gives the planner more
transitions to manage~\citep{skillopt}.

\subsection{Skill Adaptation Through Execution}

Skill discovery offers ways to learn the units of a plan from experience.
Methods discover diverse or predictable behaviors~\citep{diayn,dads},
build graphs of composable skills~\citep{deep_skill_graphs}, and infer task
hierarchies from trajectories or demonstrations~\citep{neural_task_graphs,hisd,deng2025open}.
Language-model agents expand skill libraries through task proposal, program
generation, validation, and retrieval~\citep{voyager,agentic_skill_discovery,skillrl,skillopt}.
Other approaches compose successful behaviors into reusable higher-level
skills~\citep{boss,herakles}. For CoGrow, the question is how to adapt a
skill already in use when it repeatedly blocks progress.

One response to such a failure is to improve how the skill is learned.
Execution feedback can guide revisions to skill instructions, reward
functions, and success conditions~\citep{skillrl,eureka,text2reward,language_to_rewards,agentic_skill_discovery}.
The states from which a controller practices also matter. Prior methods
expand training starts backward from goals~\citep{florensa2017reverse},
revisit archived states~\citep{ecoffet2021goexplore}, or use a guide policy
to reach states where the learner takes over~\citep{uchendu2023jsrl}.
CoGrow starts local training from states that the current agent reaches
when it enters a bottleneck skill. Subsequent task executions refresh these
states as upstream policies and routing decisions change.

The closest approaches also refine skill specifications
through policy learning.
SCALAR~\citep{scalar} revises symbolic preconditions and
effects, while CODE-SHARP~\citep{code_sharp} evolves skill
definitions and prerequisite dependencies.
However, these methods primarily evolve what individual
skills represent, rather than how they are organized
and executed to solve a task.
In contrast, CoGrow explicitly evolves the planner's
executable harness alongside the controllers.
It can change not only the definition of a skill,
but also the granularity, execution order, and conditional
routing of skills according to the evolving capabilities
of the controllers.
This enables co-evolution at both the organizational
and policy levels.

\section{Method}
\label{chap:CoGrow}


The goal of CoGrow is to achieve agentic evolution, by addressing the capability mismatch between the skill decomposition of the planner and the skill execution of controllers.
In this section, we first define the learning
problem, then describe how CoGrow leverages execution bottlenecks to guide planner refinement and controller learning.

\begin{figure*}[t]
    \centering
    \includegraphics[width=\linewidth]{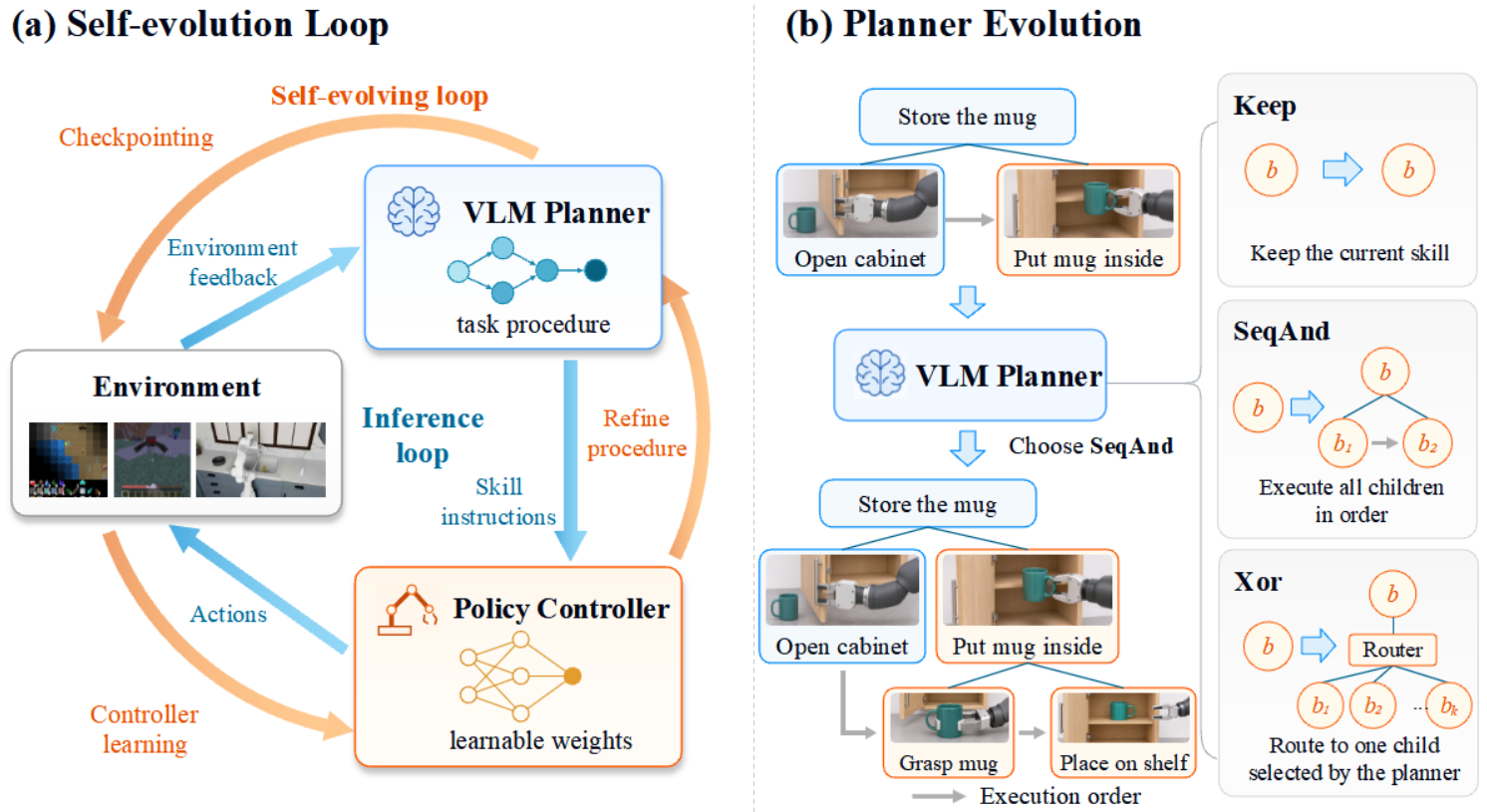}
    \caption{\textbf{(a) The Overall Self-evolution Loop of CoGrow.} Blue arrows show closed-loop execution: the planner harness
    issues skill instructions, the controller takes environment actions,
    and execution feedback returns to the planner. Orange arrows show the co-evolution loop: bottleneck feedback guides controller learning and
    refinement of the task procedure.
    \textbf{(b) The Procedure of Planner Evolution.} The planner can retain a skill (Keep), split it
    into sequential subskills (SeqAnd), or introduce conditional
    routes (\textbf{Xor}). The example refines a coarse skill
    into new skills that the controllers can learn separately.}
    \label{fig:CoGrow}
    \end{figure*}

\subsection{Problem Definition}
\label{sec:problem-definition}

We consider a task-conditioned sequential decision problem in which an
agent can improve an executable planner harness $\mathcal{G}$
and the skill controllers $\Pi$. Given a task instruction
$g$, the environment has latent state $s_t$, observation $o_t$, native
action $a_t\in\mathcal{A}_{\mathrm{env}}$, transition dynamics $P$, and
task reward $r_t=R_g(s_t,a_t,s_{t+1})$.
Decisions use the available observation and execution history $h_t$.
The harness defines skill objectives, invocation order, and conditional
routing; $\Pi=\{\pi_k\}_{k=1}^{K}$ contains the controller scripts or policies that execute
those skills. At skill-selection times $t_j$, the interaction is
\begin{equation}
\begin{aligned}
    k_j &\sim \mu_{\mathcal{G}}(\cdot\mid h_{t_j},g),\\
    a_t &\sim \pi_{k_j}(\cdot\mid h_t),
    \qquad t_j\leq t<t_{j+1},
\end{aligned}
\label{eq:hierarchical_execution}
\end{equation}
where $\mu_{\mathcal{G}}$ is the skill-selection rule induced by the
harness. A controller acts until its skill terminates or control switches.
Skill granularity is the scope of behavior assigned to each policy.
Skill organization specifies how these behaviors are composed together.

Our objective is the expected task return of the complete agent as follows:
\begin{equation}
    J(\Pi,\mathcal{G};g)
    =\mathbb{E}_{\Pi,\mathcal{G},P}
    \left[\sum_{t=0}^{T-1}\gamma^t r_t\,\middle|\,g\right],
    \label{eq:agent_objective}
\end{equation}
with horizon $T$ and discount $\gamma\in(0,1]$.
Improving $\Pi$ changes which skills the agent can execute reliably;
revising $\mathcal{G}$ changes the behaviors those policies must learn.
The number and meaning of skills may therefore evolve during training.
CoGrow coordinates these updates using failures in complete-task execution,
so that controller capabilities and planner harness adapt to each other, with an adaptive skill granularity.

Figure~\ref{fig:CoGrow}(a) shows the resulting closed loop. During
execution, the harness supplies skill instructions, controllers produce
native actions, and the environment returns feedback. During evolution,
the same feedback directs learning toward bottleneck controllers and,
when that learning stalls, motivates a revision of the harness. The
revised skills then become the objectives of further controller learning.

\subsection{Executable Planner Harness}
\label{sec:planner}
\label{sec:brain}

Inspired by ~\citet{pei2013taog}, we implement the harness $\mathcal{G}$ as a control tree $\mathcal{T}$.
Each leaf assigns a local objective to a controller and specifies when
that skill is complete. Internal nodes compose skills through sequential
execution (\textsc{SeqAnd}) or conditional routing (\textsc{Xor}).
The tree therefore makes both skill boundaries and transfer rules
explicit. A pretrained large vision language model proposes and revises this executable
harness. Its model weights remain frozen. Thus, planner evolution changes
the harness, while controller evolution changes the controller policies' weights.

CoGrow starts with a coarse task procedure. Fresh closed-loop rollouts
execute the current tree and controllers from task initial states,
recording information including skill-entry contexts, completion outcomes, handoff states, and
failure trajectories. The planner combines this evidence with previous
learning attempts to select a bottleneck stage $b$ that limits task
completion. What is worth noting is that bottlenecks can arise within a skill or at its prefix: a stage
may satisfy its own objective yet leave the next controller in a state
from which it rarely succeeds.

Once a bottleneck is identified, CoGrow first trains the
corresponding controller under its current skill definition by reinforcement learning.
If the controller continues to improve, CoGrow retains the
existing definition. If learning plateaus while failures
persist, the planner revises the skill's scope or routing.
This allows the planner to adapt task decomposition to the
actual capabilities of the controllers.

\subsection{Bottleneck-Focused Controller Learning}
\label{sec:controllers}
\label{sec:cerebellum}

CoGrow uses online PPO to train the controllers associated
with bottleneck skills. Rather than starting every rollout
from a task initial state and repeatedly executing already
reliable skills, we maintain an environment checkpoint buffer $\mathcal{D}_v$ of recent
entry states for each skill $v$, collected during end-to-end
task execution. When a bottleneck $b$ is identified, we sample
initial states from $\mathcal{D}_b$ and train its controller
$\pi_b$ with the local reward $r_b$. While local rewards guide
controller learning toward individual skill objectives,
the effectiveness of the updated controllers is still evaluated
through end-to-end task execution.

Each sampled checkpoint is restored to generate a new
trajectory under the current policy, concentrating learning
on the states where the bottleneck is encountered in practice.
Existing tools and scripted skills remain unchanged, while
learnable controllers are updated through RL.

Local training is interleaved with fresh end-to-end task
rollouts. As upstream controllers improve or the task procedure
evolves, these rollouts refresh downstream entry-state buffers
and assess whether local improvements translate into higher
task success. This keeps controller learning aligned with the
state distribution induced by the evolving agent. By concentrating interactions on difficult stages, CoGrow collects more informative training data, substantially
increasing the density of learning signals and improving
sample and training efficiency.

More specific training settings
are provided in Appendices~\ref{app:CoGrow-details}
and~\ref{app:experimental-details}.

\subsection{Harness Refinement}
\label{sec:tree-evolution}

When bottleneck learning plateaus while failures persist, the planner
reviews the current tree $\mathcal{T}$, execution evidence
$\mathcal{E}_b$, and memory $\mathcal{M}$ of earlier attempts.  It can propose
\begin{equation}
\begin{aligned}
    (z,\mathcal{T}')
    &=\operatorname{Planner}(\mathcal{T},b,\mathcal{E}_b,\mathcal{M}),\\
    z&\in\{\textsc{Keep},\textsc{SeqAnd},\textsc{Xor}\}.
\end{aligned}
\label{eq:structural_proposal}
\end{equation}
Among these three options of the planner, \textsc{Keep} retains the current skill organization, and the other two
operations revise a local part of the tree, as illustrated in
Figure~\ref{fig:CoGrow}(b).

\paragraph{Sequential decomposition.}
If failures reveal intermediate objectives with a consistent order,
the planner replaces a coarse skill by
\begin{equation}
    v\longrightarrow\operatorname{SeqAnd}(v_1,\ldots,v_{\ell}).
    \label{eq:SeqAnd_refinement}
\end{equation}
The children execute in order, and their completion completes the
parent. Each child now has a more focused learning objective, with
explicit handoffs connecting the stages. For example, the manipulation
illustration separates grasping a mug from placing it on a shelf.

\paragraph{Conditional routing.}
If the planner thinks that distinct entry contexts require different strategies, it can
instead propose
\begin{equation}
    v\longrightarrow\operatorname{Xor}_{f_v}(v_1,\ldots,v_{\ell}),
    \quad i=f_v(h_{t_j}),
    \label{eq:xor_refinement}
\end{equation}
where $f_v$ selects a child from the environment’s feedback. Only that
child executes, and its completion completes the parent. This enables the harness to design conditional branches, giving it greater expressiveness and flexibility.

\paragraph{Learning under the revised harness.}
When the planner revises a skill, CoGrow trains the affected
controllers under the new skill definitions. To determine
whether the revision is beneficial, we compare the original
and revised agents through fresh end-to-end task rollouts.
The planner decides whether to accept the revision based on
task-level performance and previous refinement attempts.
The result is recorded in $\mathcal{M}$, and the agent
continues to identify and resolve new bottlenecks and enter the next evolution iteration.

Through this loop, the planner harness adapts the task procedure
to the capabilities of the controllers, while the controllers
learn to execute the revised procedure.

\begin{table*}[t]
    \centering
    \caption{Success Rate(\%) on Minecraft item-acquisition tasks. All methods use the same pretrained controller initialization yet with different planners. CoGrow refines the planner with frozen controllers (w/o RL) or with targeted controller evolution (w/ RL). Each difficulty tier shows two example tasks and the average success rate over all ten. The Overall Avg. covers all 30 tasks. Bold and underlined values mark the best and second-best means in each column.}
    \label{tab:minecraft-main}

    \fontsize{7.9}{9.4}\selectfont
    \setlength{\tabcolsep}{1.4pt}
    \renewcommand{\arraystretch}{1.13}
    \begin{tabular*}{\textwidth}{@{\extracolsep{\fill}}l*{10}{c}@{}}
    \toprule
    \multirow{2}{*}{Method}
    & \multicolumn{3}{c}{Simple}
    & \multicolumn{3}{c}{Medium}
    & \multicolumn{3}{c}{Hard}
    & \multirow{2}{*}{\shortstack{Overall\\Avg.}} \\
    \cmidrule(lr){2-4}
    \cmidrule(lr){5-7}
    \cmidrule(lr){8-10}

        & \shortstack{\includegraphics[height=1.45em]{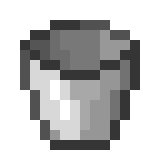}\\[-1pt]Bucket}
        & \shortstack{\includegraphics[height=1.45em]{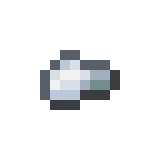}\\[-1pt]Iron Nugget}
        & \textit{Avg.}

        & \shortstack{\includegraphics[height=1.45em]{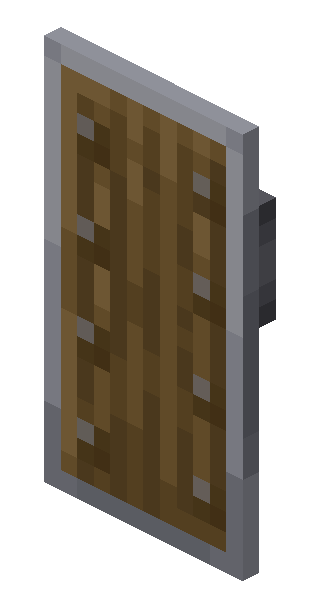}\\[-1pt]Shield}
        & \shortstack{\includegraphics[height=1.45em]{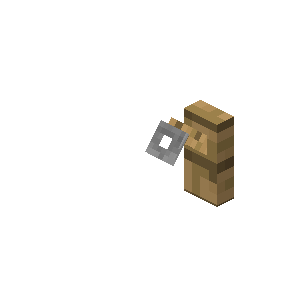}\\[-1pt]Tripwire Hook}
        & \textit{Avg.}

        & \shortstack{\includegraphics[height=1.45em]{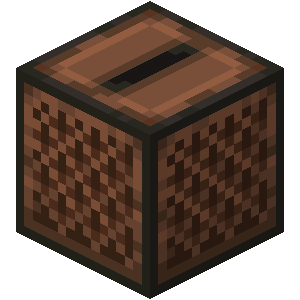}\\[-1pt]Jukebox}
        & \shortstack{\includegraphics[height=1.45em]{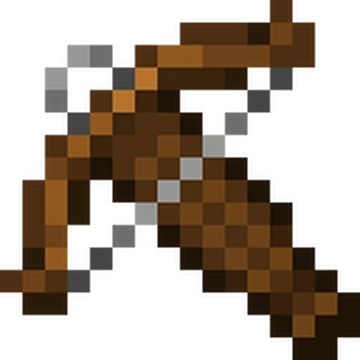}\\[-1pt]Crossbow}
        & \textit{Avg.}

        & \\
    \midrule

    \multicolumn{11}{l}{\cellcolor[HTML]{E1EAFF}\textbf{Baselines}} \\

    GPT-5.6~\citep{gpt56}
        & 6.3
        & 3.1
        & $19.7$
        & 0.0
        & 15.6
        & $10.6$
        & 0.0
        & 0.0
        & $3.1$
        & $11.1$ \\

    Reflexion~\citep{reflexion}
        & \textbf{84.4}
        & 28.1
        & $80.6$
        & 28.1
        & 37.5
        & $37.5$
        & 0.0
        & 25.0
        & $16.3$
        & $44.8$ \\

    Plan4MC~\citep{plan4mc}
        & \textbf{84.4}
        & \underline{90.6}
        & $84.7$
        & 28.1
        & 37.5
        & $36.9$
        & 31.3
        & 15.6
        & $22.5$
        & $48.0$ \\

    DEPS~\citep{deps}
        & \textbf{84.4}
        & 68.8
        & $84.4$
        & 28.1
        & 53.1
        & $40.3$
        & 0.0
        & 25.0
        & $16.3$
        & $47.0$ \\

    Optimus-1~\citep{optimus1}
        & 50.0
        & 46.9
        & $77.5$
        & 21.9
        & 50.0
        & $35.6$
        & 15.6
        & \underline{31.3}
        & $21.9$
        & $45.0$ \\

    JARVIS-1~\citep{jarvis1}
        & \underline{81.3}
        & 65.6
        & $85.6$
        & 28.1
        & 0.0
        & $35.9$
        & 21.9
        & \underline{31.3}
        & $12.5$
        & $44.7$ \\

    BAR-static~\citep{du2025bar}
        & \textbf{84.4}
        & 71.9
        & $76.3$
        & \underline{46.9}
        & 31.3
        & $34.1$
        & 0.0
        & 25.0
        & $16.6$
        & $42.3$ \\

    XENON~\citep{xenon}
        & \textbf{84.4}
        & 68.8
        & $88.4$
        & 31.3
        & 43.8
        & $\underline{43.8}$
        & 37.5
        & \textbf{43.8}
        & $26.9$
        & $53.0$ \\

    PSN~\citep{psn2026}
        & 78.1
        & 81.3
        & $79.4$
        & 34.4
        & 46.9
        & $35.3$
        & 25.0
        & 18.8
        & $22.8$
        & $45.8$ \\

    MineEvolve~\citep{xie2026mineevolve}
        & 75.0
        & 84.4
        & $87.8$
        & 43.8
        & 62.5
        & $41.3$
        & 34.4
        & \textbf{43.8}
        & $\mathbf{31.9}$
        & $\underline{53.6}$ \\

    \multicolumn{11}{l}{\cellcolor[HTML]{FEF1F1}\textbf{Ours}} \\

    CoGrow w/o RL
        & \textbf{84.4}
        & \underline{90.6}
        & $\underline{94.1}$
        & 34.4
        & \underline{68.8}
        & $41.6$
        & \underline{43.8}
        & 18.8
        & $22.8$
        & $52.8$ \\

    CoGrow w/ RL
        & \textbf{84.4}
        & \textbf{96.9}
        & $\mathbf{94.7}$
        & \textbf{62.5}
        & \textbf{75.0}
        & $\mathbf{53.1}$
        & \textbf{65.6}
        & 21.9
        & $\underline{28.1}$
        & $\mathbf{58.6}$ \\

    \bottomrule
    \end{tabular*}
\end{table*}

\section{Experiments}
\label{sec:experiments}

We evaluate CoGrow across a wide range of embodied environments, from
open-ended games to robotic manipulation. We test whether refining the skill decomposition of the planner and training the controllers together
improves long-horizon task success. In \textbf{Minecraft}, all methods start with
the same pretrained controller, allowing us to study how agents build on
existing skills across 30 tasks. 
In \textbf{Craftax}, controllers learn from
scratch to achieve 4 long-horizon goals. In \textbf{RoboCasa}, we test whether CoGrow can generalize well to robotic tasks. Further, we conduct several ablation studies to validate the effectiveness of the key components of CoGrow.






\subsection{Minecraft: Organizing Pretrained Skills}
\label{sec:minecraft}

\paragraph{Setup.}
We evaluate CoGrow in MineStudio~\citep{minestudio} on 30 long-horizon
item-acquisition tasks adapted from the MCU benchmark~\citep{mcu}. Different from MCU, we introduce more challenging initial conditions by varying the
available ingredients, completed prerequisites, and nearby resources. These resulting conditions extend the episode of most tasks from the typical budget of fewer than 1,000 frames
to at least 3,000 frames.
Based on human judgments of task length and execution difficulty,
we divide the tasks into three difficulty tiers, Simple, Medium,
and Hard, with ten tasks in each tier.

For a fair comparison, all methods start with the same pretrained STEVE-1 controller. They also share the same task initializations and interaction budgets for each episode.
We evaluate CoGrow both with frozen controllers (w/o RL)
and with controller evolution (w/ RL).

We compare CoGrow with existing long-horizon agents in
Minecraft, including JARVIS-1, XENON, DEPS, Reflexion,
Plan4MC, Optimus-1, BAR-static, PSN, and MineEvolve,
as well as a GPT-5.6-sol baseline.
 High-level VLM~(vision-language model) calls use \texttt{gpt-5.6-sol} with
 \texttt{xhigh} reasoning effort across methods.
Each method is evaluated on 32 episodes per task.
Table~\ref{tab:minecraft-main} reports representative tasks
and average success rates across each difficulty tier
and all 30 tasks.

\paragraph{Results.}
Most methods achieve average success rates from 40\% to 60\%.
This range can be attributed to the capabilities of the shared pretrained controller. 
Among them, CoGrow achieves 58.6\% and outperforms the strongest baseline, MineEvolve (53.6\%), a relative improvement of \textbf{9.3\%}.
These results demonstrate the advantage of our design in co-evolution: the planner refines the skill tree to controller capabilities, while the controllers learn to overcome execution bottlenecks, expanding the capabilities available to the planner.


\begin{table*}[t]
    \centering
    
    \caption{Success Rate (\%) on four long-horizon Craftax tasks. We compare general RL algorithms, agents that organize skills, and baselines with a prescribed skill structure. Avg. gives equal weight to each goal. Bold and underlining mark the two highest scores per column, in that order.}

\label{tab:craftax-full}

    \footnotesize
    \setlength{\tabcolsep}{4pt}
    \renewcommand{\arraystretch}{1.13}
    \begin{tabular*}{\textwidth}{@{\extracolsep{\fill}}lccccc@{}}
    \toprule

    Method
    & \shortstack{Collect\\diamond}
    & \shortstack{Enter\\dungeon}
    & \shortstack{Unlock gnomish\\ladder}
    & \shortstack{Enter gnomish\\mines}
    & Avg. \\

    \midrule

    \rowcolor[HTML]{F3F5F7}
    \multicolumn{6}{@{}l}{\textbf{General RL baselines}} \\

    PPO~\citep{ppo}
      & 7.19 & 48.24 & 0.98 & 0.07 & 14.12 \\

    PQN~\citep{pqn}
      & 5.92 & 53.26 & 0.36 & 0.00 & 14.88 \\

    PPO-RNN
      & 11.85
      & \underline{78.84}
      & 0.03
      & 0.00
      & \underline{22.68} \\

    \addlinespace[2pt]
    \rowcolor[HTML]{EAF1FB}
    \multicolumn{6}{@{}l}{\textbf{Structured and skill-based baselines}} \\

    Voyager~\citep{voyager}
      & 2.31 & 70.74 & 1.33 & 0.03 & 18.60 \\

    ARM-FM~\citep{armfm}
      & 10.77 & 69.56 & 3.39 & 0.03 & 20.94 \\

    \addlinespace[2pt]
    \rowcolor[HTML]{EEF5EC}
    \multicolumn{6}{@{}l}{\textbf{Prescribed skill structure}} \\

    Human-designed prior
      & 6.61 & 50.59 & 0.39 & 0.03 & 14.40 \\
      
Strong prior~\citep{scalar}
  & \underline{12.01}
  & 37.86
  & \underline{9.41}
  & \underline{1.24}
  & 15.13 \\

    \addlinespace[2pt]
    \rowcolor[HTML]{FCEFEA}
    \multicolumn{6}{@{}l}{\textbf{Ours}} \\

    CoGrow
      & \textbf{24.35}
      & \textbf{90.07}
      & \textbf{30.11}
      & \textbf{15.98}
      & \textbf{40.13} \\

    \bottomrule
    \end{tabular*}

  \end{table*}

Specifically, with frozen controllers, harness evolution alone already achieves 52.8\% success, outperforming most baselines. 
Note that the strongest baselines XENON and MineEvolve adopt a harness that was specialized for Minecraft tasks, such as item dependency graphs and inventory-based progress monitoring. 
In comparison, our harness design is generic without any environment-specific assumption. Despite of such weak starting point, our method can still achieve good performance, with only 0.2/0.8 percentage points below the strongest baselines.
These results suggest that our method can start from general harness initialization and automatically learn the domain knowledge into the skill tree. 

By further evolving the controllers, CoGrow improves its
average success rate from 52.8\% to 58.6\%, turning the
small deficit into a 5.0 percentage point lead.
The largest gain is observed on Medium tasks (41.6\% to
53.1\%), followed by Hard tasks (22.8\% to 28.1\%).
These results demonstrate the importance of controller
evolution in overcoming the limitations of pretrained skills,
particularly in more challenging long-horizon tasks.

\subsection{Craftax: Learning Skills from Scratch}
\label{sec:craftax-full}

\paragraph{Setup.}
Different from Minecraft with pretrained controllers, in this section, we evaluate our method with the controllers learned from scratch. In Craftax~\citep{craftax}, we test four long-horizon goals:
CollectDiamond, EnterDungeon, UnlockGnomishLadder, and EnterGnomishMines.
Low-level policies start from random weights, and checkpoints are
selected within an 800M-interaction development budget. CoGrow therefore revises its skill organization while the controllers
are still learning to execute the skills. Baselines include general RL methods (PPO, PQN, PPO-RNN),
structured and skill-based agents (ARM-FM, Voyager), and PPO with either
human-designed or SCALAR-derived priors. All methods
use the same observation setting. For each task and each of three
training seeds, the checkpoint with the highest success rate on 256
fresh-start development episodes is selected and tested on 1,024 independent
episodes. Table~\ref{tab:craftax-full} reports the mean across seeds
and the unweighted average across goals.

\paragraph{Results.}
CoGrow leads on all four goals and achieves 40.13\% average success,
compared with 22.68\% for PPO-RNN, a \textbf{76.9\%} relative improvement.
Its success rates are 24.35\% on CollectDiamond, 90.07\% on EnterDungeon,
30.11\% on UnlockGnomishLadder, and 15.98\% on EnterGnomishMines.
The strongest corresponding baseline results are 12.01\%, 78.84\%,
9.41\%, and 1.24\%. These results demonstrate the effectiveness of CoGrow
on longer-horizon tasks.
Together with Minecraft, these results also demonstrate that our framework is effective both when the pretrained controllers are available initially and when the controllers are learned from scratch.

\subsection{RoboCasa: Robotic Tasks}
\label{sec:RoboCasa}

\begin{table*}[t]
\centering
\caption{Success Rate (\%) on 9  RoboCasa embodied tasks. The baselines use native rewards or a fixed shaping prior. Avg. gives equal weight to each task. Bold marks the best score in each column, and underlining marks a unique runner-up at the displayed precision.}
\label{tab:RoboCasa-200k}
\footnotesize
\setlength{\tabcolsep}{2.4pt}
\renewcommand{\arraystretch}{1.13}
\begin{tabular*}{\textwidth}{@{\extracolsep{\fill}}l*{10}{c}@{}}
\toprule
\multirow{2}{*}{Method} & \multicolumn{4}{c}{Microwave} & \multicolumn{2}{c}{Drawer} & \multicolumn{2}{c}{Stove} & Coffee machine & \multirow{2}{*}{Avg.} \\
\cmidrule(lr){2-5}\cmidrule(lr){6-7}\cmidrule(lr){8-9}\cmidrule(lr){10-10}
 & Close & Open & On & Off & Close & Open & On & Off & Start & \\
\midrule
\multicolumn{11}{l}{\cellcolor[HTML]{E1EAFF}\textbf{Baselines}} \\
PQN-AC & 16.20 & 0.00 & 0.00 & 0.00 & 26.62 & 0.00 & 0.00 & 0.00 & 0.00 & 4.76 \\
PPO native & 2.29 & 0.07 & 0.00 & 0.04 & 84.94 & 0.00 & 0.00 & 0.00 & 0.00 & 9.70 \\
PPO+prior & \underline{99.89} & \underline{97.73} & \underline{98.32} & \underline{56.30} & \textbf{99.65} & 0.00 & \underline{39.48} & \underline{0.68} & \underline{44.57} & \underline{59.62} \\
\multicolumn{11}{l}{\cellcolor[HTML]{FEF1F1}\textbf{Ours}} \\
CoGrow & \textbf{99.99} & \textbf{97.95} & \textbf{99.58} & \textbf{83.63} & \underline{99.35} & \textbf{24.14} & \textbf{69.04} & \textbf{14.73} & \textbf{62.85} & \textbf{72.36} \\
\bottomrule
\end{tabular*}
\end{table*}

Going further, we evaluate CoGrow on RoboCasa, testing whether
our method can generalize to robotic tasks.
Additional experiments on Language Table are provided in
Appendix~\ref{app:language-table-details}.

In RoboCasa~\citep{RoboCasa2024}, we evaluate nine tasks
involving a coffee machine, a microwave, a drawer, and a stove.
We compare CoGrow with native-reward PPO, fixed-prior PPO,
and PQN-AC. The results are shown in Table~\ref{tab:RoboCasa-200k}.
CoGrow achieves the highest success rate on 8 of the nine
tasks, with an average success rate of 72.36\%, representing
a \textbf{21.4\%} relative improvement over fixed-prior PPO,
the strongest baseline.
Note that the strongest baseline relies on human-designed
task-specific priors provided before training.
CoGrow nevertheless outperforms this baseline, suggesting
that it can automatically discover useful task-specific
priors through evolution.
Compared with native-reward PPO, which receives no
task-specific prior, CoGrow improves the average success rate
from 9.70\% to 72.36\%.
These results further validate the generality of our method.
Detailed experimental protocols and learning curves are
provided in Appendix~\ref{app:experimental-details}.

\textbf{These robotic experiments reveal an interesting finding.}
Actions that appear atomic to humans may not be optimal
learning units for controllers.
Through automatic evolution, CoGrow discovers that such
actions can be further decomposed to better align with
controller capabilities.
For example, a single skill ``\textit{close the drawer}''
can be refined into three finer-grained skills: reaching
for the handle, making contact with it, and pushing the
drawer closed.
These stages involve distinct control objectives that are
often implicit in human-designed procedures.
By refining the task procedure based on execution feedback,
CoGrow constructs an execution harness that organizes skills
at a granularity suited to both the task and the evolving
capabilities of the controllers, thereby facilitating
their learning and task completion.

\begin{table*}[t]
\centering

\caption{Success Rate(\%) on six Minecraft tasks with different planner harnesses. The upper group trains the controllers with PPO. The lower row freezes the controllers to isolate the gain from training. Superscripts give the standard deviation across tasks. Bold and underlined values mark the best and second-best in each column.}

\label{tab:minecraft-ablation}

\footnotesize
\setlength{\tabcolsep}{2pt}
\renewcommand{\arraystretch}{1.13}
\begin{tabular*}{\textwidth}{@{\extracolsep{\fill}}lccccccc@{}}
\toprule
Variant & Bucket & Iron Nugget & Shield
& Tripwire Hook & Jukebox & Crossbow
& Avg. \\
\midrule

\rowcolor[HTML]{EAF1FB}
\multicolumn{8}{@{}l}{\textbf{Planner harness with controller training}} \\

Point (GPT-5.6)
  & 6.3 & 3.1 & 0.0 & 15.6 & 0.0 & 0.0
  & $4.2^{\pm 5.6}$ \\

Chain (SeqAnd only)
  & \textbf{87.5} & 78.1 & \textbf{62.5} & 31.3 & 18.8 & \textbf{43.8}
  & $53.6^{\pm 24.6}$ \\

Code (Python)
  & 81.3 & \textbf{96.9} & \underline{56.3} & 25.0 & 37.5 & \underline{37.5}
  & $55.7^{\pm 25.7}$ \\

CoGrow
  & \underline{84.4} & \textbf{96.9} & \textbf{62.5}
  & \textbf{75.0} & \textbf{65.6} & 21.9
  & $\mathbf{67.7}^{\pm 23.5}$ \\

\addlinespace[2pt]
\rowcolor[HTML]{FCEFEA}
\multicolumn{8}{@{}l}{\textbf{Frozen controllers}} \\

CoGrow w/o RL
  & \underline{84.4} & \underline{90.6} & 34.4
  & \underline{68.8} & \underline{43.8} & 18.8
  & $\underline{56.8}^{\pm 26.4}$ \\

\bottomrule
\end{tabular*}

\end{table*}

\begin{figure*}[t]
\centering
\includegraphics[width=.95\linewidth]{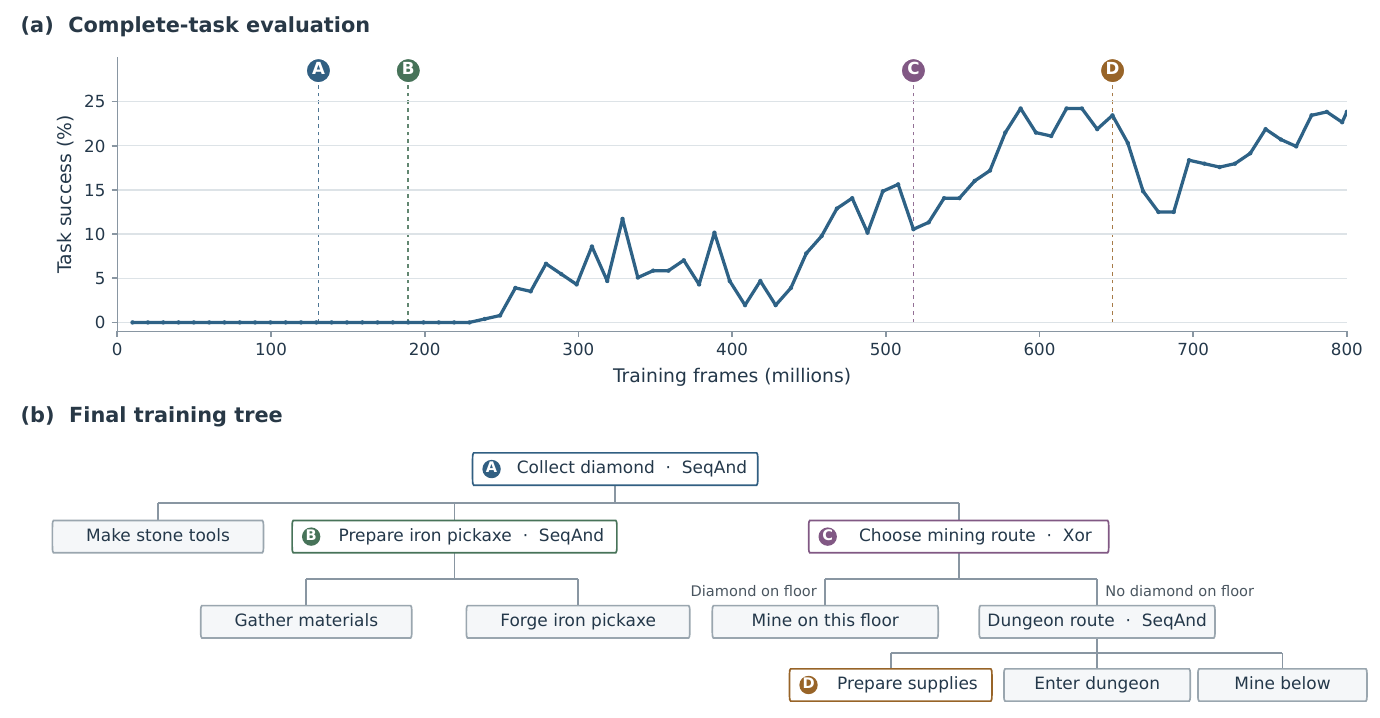}
\caption{\textbf{Case study on the CollectDiamond task}. Letters mark the four main changes to tree structure and identify the corresponding nodes below.
Sequential children of a SeqAnd node execute from left to right; the XOR node selects
a route from the state at entry.}
\label{fig:craftax-diamond-evolution}
\end{figure*}

\subsection{Ablation Studies}
\label{sec:ablations}

CoGrow involves several design choices about how the planner and
controllers adapt to one another. We focus our core ablations on three
questions central to this interaction. First, should skill boundaries
change as controllers learn? Second, how should the planner harness
represent skills so that it can revise them from execution feedback?
Third, once the planner can revise the harness, how much does the agent
gain from training the bottleneck controllers? 


\paragraph{Adaptive organization and prescribed priors.}
A skill boundary determines what one controller must accomplish before
the next can take over: coarse skills can be hard to learn, while finer skills make planning harder. We examine whether these boundaries should be
specified in advance or revised as the agent gains experience.
The human-designed prior uses achievement-bonus shaping and retains a single skill. SCALAR~\citep{scalar} uses a VLM to generate an initial skill structure as a strong prior. During training, the model can revise individual skill nodes while keeping the structure fixed. Our strong-prior baseline reproduces this procedure in Full Craftax, including the adaptive node updates. Both train their policies within the supplied organization and retain their
respective shaping and training-control updates. CoGrow starts with a
single broad skill and uses execution feedback to revise its skill
boundaries and the shaping associated with them.

In Table~\ref{tab:craftax-full}, CoGrow reaches 40.13\% average success,
compared with 14.40\% for the single-skill prior and 15.13\% for the
prescribed modules. The difference is visible on all four goals.
For example, CoGrow reaches 30.11\% on UnlockGnomishLadder and 15.98\%
on EnterGnomishMines, where the strong prior reaches 9.41\% and 1.24\%,
respectively. CoGrow's gains
suggest that it helps to let observed difficulties guide where to divide
a task and what progress to reward within each resulting skill.
Appendix~\ref{app:craftax-curves} provides the corresponding learning
curves.

\paragraph{Planner harness.}
We compare four planner harnesses for selecting and invoking skills,
all with PPO adaptation of the low-level controllers as shown in Table~\ref{tab:minecraft-ablation}. \emph{Point} selects a skill
directly from the goal. \emph{Chain} arranges skill calls in a linear
\textsc{SeqAnd} sequence. \emph{Code} uses a Python program designed by GPT-5.6 Sol to select the next skill based on the current state. \emph{CoGrow} organizes
skill calls in a tree, using \textsc{SeqAnd} for ordered execution and
\textsc{Xor} for conditional routing. Chain, Code, and CoGrow all use
GPT-5.6 Sol to revise their respective sequences, programs, or trees
from rollout feedback under the same budget.

CoGrow achieves 67.7\% average success across the six tasks, compared
with 55.7\% for Code, 53.6\% for Chain, and 4.2\% for Point.
Notably, Code gives the planner the most freedom to revise the task
procedure. CoGrow's higher success under the same revision budget
suggests that constraining each update to an observed bottleneck can
be more effective than allowing the planner to refine or rewrite the entire task
procedure.

\paragraph{Targeted controller adaptation.}
We next remove bottleneck-focused PPO from CoGrow. 
Freezing the controllers reduces six-task average
success from 67.7\% to 56.8\%, a drop of 10.9 percentage points.
The largest drops occur on Shield (62.5\% to 34.4\%) and
Jukebox (65.6\% to 43.8\%), with smaller drops on other tasks. These results suggest that when controllers struggle to execute
bottleneck skills, tree revision alone can yield only limited gains
in overall task success.

\subsection{Case Study}
\label{app:evolution-cases}

Figure~\ref{fig:craftax-diamond-evolution} illustrates how
CoGrow evolves its skill tree for the CollectDiamond task in Craftax.

The agent starts with a single skill for the entire task.
Although it learns to collect iron, it fails to obtain a
diamond.
In Split~A, CoGrow decomposes the task into three stages:
crafting stone tools, forging an iron pickaxe, and mining
a diamond.
However, the agent often collects enough iron but fails
to craft a pickaxe.
CoGrow therefore separates material gathering from forging
in Split~B.
This allows the forging controller to directly practice
crafting from states where the required materials are
already available.
The agent achieves its first success after this revision,
and its success rate continues to increase.

At 518M frames, CoGrow discovers that mining requires
different strategies in different situations.
In Split~C, it introduces two conditional branches:
mining diamonds on the current floor if available,
or searching underground otherwise.
The two controllers can now specialize in their respective
objectives, leading to faster improvement.

As the agent becomes more capable, new bottlenecks emerge.
The agent sometimes enters the dungeon without sufficient
supplies or repeatedly crosses the same ladder.
In Split~D, CoGrow introduces a preparation skill that
checks health and supplies and ensures that the agent
has four torches before descent.
The existing descent and underground-search skills are
reused.
After an initial drop, the success rate gradually recovers
as the controllers adapt to the revised procedure.

We can see from above that \textbf{the optimal task
decomposition changes as the controllers learn.}
A decomposition that is suitable at an early stage of
learning may become insufficient as the agent acquires
new capabilities.
Rather than requiring a complete task procedure in advance,
CoGrow progressively discovers what to learn, how to
decompose it, and when to introduce new controllers.
The task procedure thus becomes a result of learning
rather than a prerequisite for learning. This further suggests that planner-controller co-evolution
can better unleash the planning capabilities of the planner
than evolving the planner alone.

\section{Conclusion}

We propose CoGrow, a framework for agentic co-evolution in which
the planner and controllers adapt to each other through closed-loop
execution. CoGrow uses execution feedback to identify bottleneck
skills and improve the corresponding controllers through targeted
reinforcement learning. When local learning plateaus and failures
persist, CoGrow refines the planner's skill tree and trains the
affected controllers to execute the revised skills.
Across experiments in Minecraft, Craftax, and RoboCasa, CoGrow
achieves relative gains of 9.3\%, 76.9\%, and 21.4\%, respectively,
over the strongest evaluated baseline in each environment.
Ablation studies and case studies further validate the effectiveness of the agentic co-evolution on long-horizon tasks.

We believe that agentic approaches are promising in solving the problems which the deep learning networks alone cannot address well. And we hope that this work can provide a solid reference in this exploration avenue. 

\bibliographystyle{abbrvnat}
\bibliography{arxiv/arxiv}

\clearpage

\appendix

\section{Problem Formulation}
\label{app:problem_formulation}

The environment dynamics and task reward are
\begin{equation}
    s_{t+1}\sim P(\cdot\mid s_t,a_t),
    \qquad r_t=R_g(s_t,a_t,s_{t+1}).
    \label{eq:environment_dynamics}
\end{equation}
The history $h_t$ contains the observations and execution information
available to the agent. In Equation~\eqref{eq:hierarchical_execution},
each selected skill runs until it terminates or the harness switches
control, so selection times need not be equally spaced.

The expectation in Equation~\eqref{eq:agent_objective} accounts for
task initializations, environment stochasticity, and agent decisions.
Local rewards guide controller learning, while the task reward
evaluates their combined behavior. When structural revisions change
the skills or their organization, the affected policies are adapted
under the revised harness.

\section{Environment Details}
\label{app:environment-details}

\begin{table}[!b]
  \centering
  \caption{Minecraft controls for movement, interaction, and GUI operations. Compatible inputs can be issued together.}
\label{tab:minecraft-low-level-actions}
  \footnotesize
  \setlength{\tabcolsep}{2.5pt}
    \renewcommand{\arraystretch}{1.12}
    \begin{tabularx}{\linewidth}{@{}ll>{\raggedright\arraybackslash}X@{}}
      \toprule
      Action type & Human input & Environment effect \\
      \midrule
      \multirow{7}{*}{Locomotion}
        & W & Move forward. \\
        & S & Move backward. \\
        & A & Strafe left. \\
        & D & Strafe right. \\
        & Space & Jump or swim upward. \\
        & Left Shift & Sneak. \\
        & Left Ctrl & Sprint. \\
      \midrule
      \multirow{3}{*}{Interaction}
        & Left mouse & Attack or break in-world; select a slot in a GUI. \\
        & Right mouse & Use or place in-world; transfer items in a GUI. \\
        & Q & Drop the selected item. \\
      \midrule
      \multirow{2}{*}{Inventory}
        & E & Open or close the inventory interface. \\
        & Keys 1--9 & Select the corresponding hotbar slot. \\
      \midrule
      \multirow{2}{*}{Camera/cursor}
        & Mouse X & Adjust horizontal view (yaw) or GUI cursor position. \\
        & Mouse Y & Adjust vertical view (pitch) or GUI cursor position. \\
      \midrule
      No-op / wait & No input & Issue no control while waiting for an interface or process. \\
      \bottomrule
    \end{tabularx}
\end{table}

\begin{table*}[!t]
  \centering
  \caption{The 43 native Full Craftax actions, grouped by function. The policy selects one action per step.}
\label{tab:craftax-low-level-actions}
  \footnotesize
  \renewcommand{\arraystretch}{1.12}
  \setlength{\tabcolsep}{4pt}
  \begin{tabularx}{\linewidth}{@{}>{\raggedright\arraybackslash}p{.16\linewidth}>{\raggedright\arraybackslash}X>{\raggedright\arraybackslash}p{.24\linewidth}@{}}
    \toprule
    Action type & Discrete actions (ID) & Environment effect \\
    \midrule
    No-op
      & \textsf{NOOP}~(0)
      & Apply no intentional action. \\
    \midrule
    Navigation
      & \textsf{LEFT}~(1), \textsf{RIGHT}~(2), \textsf{UP}~(3), \textsf{DOWN}~(4)
      & Move on the local grid. \\
    \midrule
    Contextual interaction
      & \textsf{DO}~(5)
      & Interact with, collect, mine, or attack the object in front of the agent. \\
    \midrule
    Recovery
      & \textsf{SLEEP}~(6), \textsf{REST}~(17)
      & Invoke the corresponding recovery mechanic when its preconditions hold. \\
    \midrule
    Placement
      & \textsf{PLACE\_STONE}~(7), \textsf{PLACE\_TABLE}~(8),
        \textsf{PLACE\_FURNACE}~(9), \textsf{PLACE\_PLANT}~(10),
        \textsf{PLACE\_TORCH}~(28)
      & Place a carried object in the world. \\
    \midrule
    Pickaxe crafting
      & \textsf{MAKE\_WOOD\_PICKAXE}~(11), \textsf{MAKE\_STONE\_PICKAXE}~(12),
        \textsf{MAKE\_IRON\_PICKAXE}~(13), \textsf{MAKE\_DIAMOND\_PICKAXE}~(20)
      & Craft a pickaxe of the selected tier. \\
    \midrule
    Sword crafting
      & \textsf{MAKE\_WOOD\_SWORD}~(14), \textsf{MAKE\_STONE\_SWORD}~(15),
        \textsf{MAKE\_IRON\_SWORD}~(16), \textsf{MAKE\_DIAMOND\_SWORD}~(21)
      & Craft a sword of the selected tier. \\
    \midrule
    Other crafting
      & \textsf{MAKE\_IRON\_ARMOUR}~(22), \textsf{MAKE\_DIAMOND\_ARMOUR}~(23),
        \textsf{MAKE\_ARROW}~(25), \textsf{MAKE\_TORCH}~(38)
      & Craft armour, ammunition, or a utility item. \\
    \midrule
    Floor traversal
      & \textsf{DESCEND}~(18), \textsf{ASCEND}~(19)
      & Move between adjacent dungeon floors when a ladder is available. \\
    \midrule
    Ranged and magic
      & \textsf{SHOOT\_ARROW}~(24), \textsf{CAST\_FIREBALL}~(26),
        \textsf{CAST\_ICEBALL}~(27)
      & Execute a ranged or magical attack. \\
    \midrule
    Potions and reading
      & \textsf{DRINK\_POTION\_} with suffix \textsf{RED}~(29), \textsf{GREEN}~(30),
        \textsf{BLUE}~(31), \textsf{PINK}~(32), \textsf{CYAN}~(33), or \textsf{YELLOW}~(34);
        \textsf{READ\_BOOK}~(35)
      & Consume an item whose effect may depend on the current episode. \\
    \midrule
    Enchantment and attributes
      & \textsf{ENCHANT\_SWORD}~(36), \textsf{ENCHANT\_ARMOUR}~(37),
        \textsf{LEVEL\_UP\_} with suffix \textsf{DEXTERITY}~(39), \textsf{STRENGTH}~(40), or \textsf{INTELLIGENCE}~(41);
       
        \textsf{ENCHANT\_BOW}~(42)
      & Improve equipment or an agent attribute. \\
    \bottomrule
  \end{tabularx}
\end{table*}

\begin{figure}[!ht]
\centering
\includegraphics[width=\linewidth]{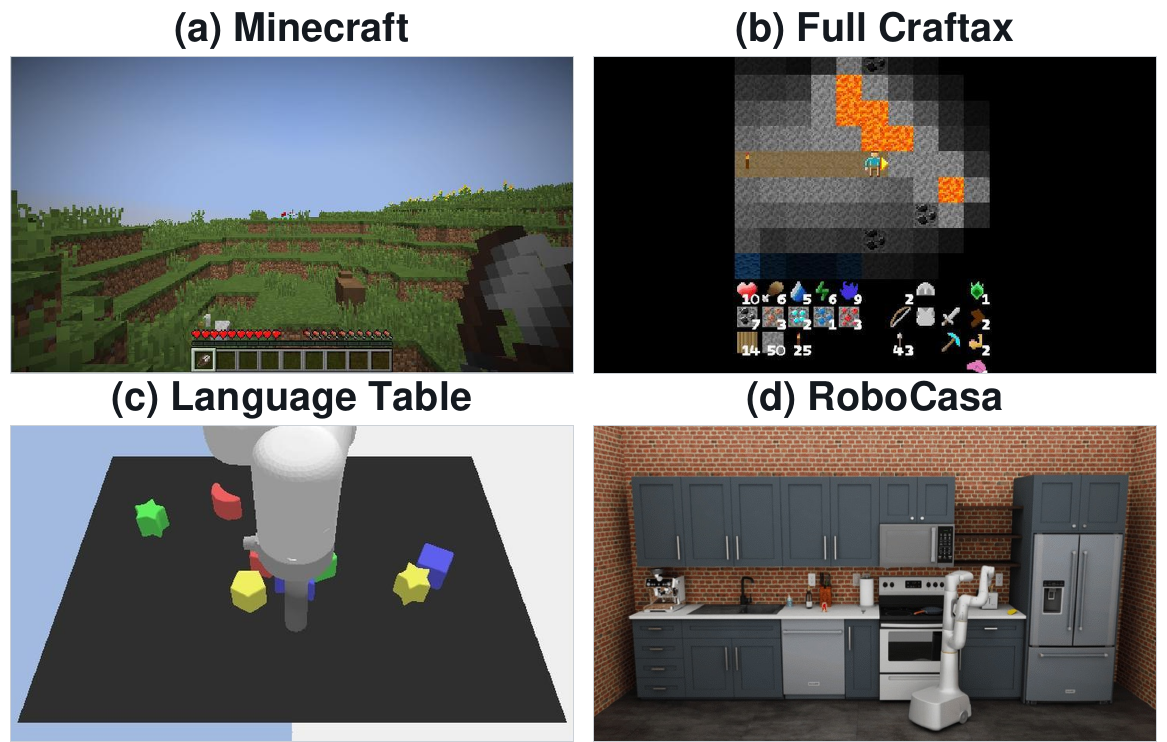}
\caption{\textbf{Experimental environments.} (a) Resource gathering in Minecraft~\citep{minedojo}. (b) Exploration in Full Craftax~\citep{craftax}. (c) Tabletop manipulation in Language Table~\citep{languagetable}. (d) Kitchen manipulation in RoboCasa~\citep{RoboCasa2024}.}
\label{fig:environment-overview}
\end{figure}

We study CoGrow in four environments that connect skill organization with
different forms of embodied control. Figure~\ref{fig:environment-overview} illustrates the tasks, from resource gathering in procedurally generated worlds to manipulating blocks and kitchen fixtures.
Training configurations, development budgets, and evaluation protocols for
all four environments are collected in Appendix~\ref{app:experimental-details}.

\subsection{Minecraft}

Minecraft is a three-dimensional sandbox in which an agent must navigate,
gather resources, manipulate its inventory, craft and smelt items, and
occasionally interact with other entities. These operations form long
dependency chains: obtaining a target item may require locating raw materials,
producing intermediate tools, opening a graphical interface, and recovering
when a prerequisite is missing. In our mixed-start suite, the spawn region is
a controlled flat $17\times17$ area. Cases vary the available inventory,
completed prerequisites, resource and container placement, and, for selected
tasks, the presence of live entities. An agent must therefore select a route
from observable conditions.

We use Minecraft~1.16.5 through MineStudio. Following the human-interface
conventions of MineDojo and VPT \citep{minedojo,vpt}, embodied interaction is
ultimately realized through
keyboard and mouse controls, while crafting, smelting, equipment management,
and container interaction take place in graphical user interfaces. In the
reported Minecraft comparisons, physical behaviors are executed by
controllers initialized from the same pretrained STEVE-1 model
\citep{steve1}, whereas shared scripted GUI skills implement interface
operations. Both count toward the episode budget.

Table~\ref{tab:minecraft-low-level-actions} summarizes the corresponding
human-equivalent controls. The agent uses a factorized action space with
864 valid button combinations and 121 camera controls
(11 bins per camera axis). Inventory and hotbar operations are masked
from the policy and handled by shared GUI scripts through the same
environment action interface. In a GUI, these scripts can also issue interaction and camera actions.

The pretrained controller receives first-person visual observations together
with a short textual skill instruction. At the planning level, CoGrow uses only
information available through the agent interface, including the observed
inventory, detected nearby entities and visible blocks, and its own execution
history. World seeds and hidden scenario identifiers are not exposed to the
planner.

\subsection{Full Craftax}

Craftax is a JAX-based benchmark designed for high-throughput open-ended
reinforcement learning \citep{craftax}. We use the Full Craftax environment,
which represents a two-dimensional, procedurally generated world with partial
observability and a discrete action space. Progress requires the agent to
balance survival needs with exploration, resource collection, crafting,
equipment upgrades, and combat. Later achievements depend on increasingly
long chains of prerequisites and on transitions into additional regions of
the world, which makes discovery harder under sparse rewards.

Our policies use the symbolic observation interface. It encodes the agent's
local spatial surroundings together with non-spatial variables such as its
inventory, equipment, and status, while leaving the remainder of the generated
world unobserved. At every environment step, the policy selects one of 43
discrete native actions. Table~\ref{tab:craftax-low-level-actions} groups the
complete action set by its environment-level function.

In the Full Craftax experiments reported in this paper, policies are
initialized from random weights and receive neither demonstrations nor a
pretrained controller. We evaluate the native achievements
CollectDiamond, EnterDungeon,
UnlockGnomishLadder, and EnterGnomishMines; the achievement
flags also provide a common success criterion across training objectives.

\subsection{Language Table}

Language Table is a simulated tabletop manipulation environment in which a
robot end effector pushes colored blocks to satisfy compositional spatial goals
\citep{languagetable}. We retain the official physics and native task predicates
but use a custom privileged state-only interface rather than the benchmark's
original RGB-and-language behavioral-cloning protocol. This setting therefore
studies online continuous control without visual-representation learning.

Each observation is a fixed-normalized 31-dimensional vector. It contains the
positions and orientations of four blocks, the actual and commanded
end-effector coordinates, the source identity, the target position and
identity (or avoid-group mask), and the native goal radius. The policy outputs
a two-dimensional continuous action $a_t=(a_x,a_y)\in[-1,1]^2$, which is
scaled to the planar end-effector command $0.1a_t\in[-0.1,0.1]^2$ before being
passed to the simulator. The environment runs at 10~Hz, and each episode
contains at most 200 actions. The zero vector requests no planar motion, and
blocks are manipulated by pushing rather than through a separate gripper
action. Even over these shorter trajectories, the controller must choose the block and its destination, then position the end effector for each push.

This interface focuses the study on whether an initially coarse control
specification should remain intact or be divided into smaller manipulation
phases. We consider BlockToAbsolute, BlockToBlock,
BlockToReloc (the official BlockToRelativeLocation task), and
SeparateBlocks. All methods use the native success predicates.

\subsection{RoboCasa}
\label{app:RoboCasa-environment}

RoboCasa is a simulated kitchen-manipulation environment with articulated
fixtures and interactive appliances~\citep{RoboCasa2024}. The nine tasks
ask the robot to open or close a drawer or microwave door, turn a microwave
or stove on or off, or start a coffee machine. These tasks require the
agent to reach the relevant fixture and interact with it to produce the
requested change in its state. Table~\ref{tab:RoboCasa-200k} groups task names by fixture. The four microwave columns correspond to
CloseMicrowave, OpenMicrowave, TurnOnMicrowave, and TurnOffMicrowave. The drawer columns refer to CloseDrawer and OpenDrawer, and the stove columns to TurnOnStove and TurnOffStove. \mbox{StartCoffeeMachine} is the coffee machine task.

Our experiments use privileged simulator-state observations, with 88
state features and a separate skill index for selecting the active policy head.
The action interface has 12 continuous dimensions. This state-based setting
studies manipulation and skill organization without requiring visual
representation learning. The same task definitions and native action
interface are used across compared methods.

Episodes begin from native resets. The episode horizon is 600 steps for
OpenMicrowave, 750 for OpenDrawer and TurnOffStove,
and 450 for the other six tasks. We measure success with RoboCasa's native task predicate.

\section{Method Details}
\label{app:CoGrow-details}

This appendix expands the execution and update rules of
Algorithm~\ref{alg:CoGrow}.
CoGrow maintains an executable control tree $\mathcal{T}$, controller
training state $\Theta$, skill-entry buffers $\{\mathcal{D}_v\}$, and
planner memory $\mathcal{M}$.
The tree specifies what each skill should accomplish and how skills
compose; reinforcement learning improves the associated controllers.
The planner uses execution feedback to choose a skill for training and decide when to revise the tree.

Algorithm~\ref{alg:CoGrow} gives the block-based refinement procedure.
Here $\Theta$ contains the controller training state and entry buffers,
and $p(d_b)$ is the plateau patience at bottleneck depth $d_b$.
Environment-specific review settings are given in
Appendix~\ref{app:experimental-details}.

\begin{algorithm}[t]
\caption{CoGrow: Collaborative Planner-Controller Evolution}
\label{alg:CoGrow}
\footnotesize
\begin{algorithmic}[1]
\REQUIRE Control tree $\mathcal{T}$; training state $\Theta$;
memory $\mathcal{M}$; patience schedule $p(\cdot)$

\WHILE{training budget remains}
    \STATE $\mathcal{E} \leftarrow
    \mathrm{FreshRollout}(\mathcal{T},\Theta)$
    \STATE Refresh entry-state buffers in $\Theta$ using $\mathcal{E}$
    \STATE $b \leftarrow
    \mathrm{Planner.Bottleneck}(\mathcal{T},\mathcal{E},\mathcal{M})$
    \STATE $\Theta \leftarrow
    \mathrm{LocalRL}(b,\mathcal{T},\Theta)$

    \IF{$\mathrm{Plateau}(b,p(d_b))$}
        \STATE $(z,\mathcal{T}') \leftarrow
        \mathrm{Planner.Propose}
        (\mathcal{T},b,\mathcal{E}_b,\mathcal{M})$

        \IF{$z \neq \textsc{Keep}$ and
            $\mathrm{Valid}(\mathcal{T}',\mathcal{E})$}
            \STATE $\Theta' \leftarrow
            \mathrm{Adapt}
            (\mathcal{T}',\mathrm{Copy}(\Theta),\mathcal{E})$
            \STATE $(\widehat{J},\widehat{J}') \leftarrow
            \mathrm{MatchedEval}
            (\mathcal{T},\Theta,\mathcal{T}',\Theta')$

            \IF{$\mathrm{Accept}(\widehat{J},\widehat{J}',\mathcal{M})$}
                \STATE $(\mathcal{T},\Theta)
                \leftarrow (\mathcal{T}',\Theta')$
            \ENDIF

            \STATE Update $\mathcal{M}$ with the proposal
            and evaluation outcome
        \ENDIF
    \ENDIF
\ENDWHILE
\end{algorithmic}
\end{algorithm}

\subsection{Skill Specification and Tree Execution}
\label{app:skill-execution}

A leaf $v$ specifies a local objective, a controller $\pi_v$, a completion
predicate $c_v$, a local training reward $r_v$, and an execution horizon
$H_v$.
The objective describes the behavior assigned to the controller, whereas
$c_v$ determines when control passes to the next stage.
The reward $r_v$ supplies the learning signal for that behavior and may
include intermediate progress as well as completion.
These local quantities are distinct from the task-level objective used
to evaluate the complete agent.
Existing tools and scripts use the same execution interface without trainable parameters.

Let $h_t$ denote the observation and execution history available to the
executor at time $t$.
On entering $v$, the executor checks $c_v(h_t)$.
An already satisfied skill completes immediately; otherwise, $\pi_v$
acts until completion, failure, or its horizon is reached.
The executor logs the entry context, actions, termination reason, and handoff state.

A \textsc{SeqAnd} node executes its children in their specified order.
It activates the first unfinished child and advances when that child
completes; the parent completes after all children have completed.
Completion is recorded in the execution history, so later stages can
consume resources produced by earlier stages without reopening them.
A \textsc{XOR} node evaluates its selector $f_v(h_{t_j})$ when entered at
time $t_j$ and executes only the selected child.
That choice is held for the current invocation, and the selected child's
completion completes the parent.
These rules apply recursively when a child is itself a subtree.
The executor maintains the active leaf, completed children, and selected
branches for the current episode.
This episode-level state is separate from planner memory $\mathcal{M}$,
which persists across training and refinement attempts.
During execution, the controllers, predicates, and selectors determine the actions and control transfers. Tree revisions take place between phases.

\subsection{Bottleneck Identification}
\label{app:bottleneck-evidence}

A fresh rollout starts from the task's initial-state distribution and
executes the complete current agent.
For each visited leaf, it supplies entry contexts, completion or failure
outcomes, interaction lengths, and handoff states, together with the
final task outcome.
CoGrow distinguishes \emph{action-required attempts}, where the controller
must act, from zero-action completions, where an upstream skill or the
initial state has already satisfied the objective.
Local controller success is measured on action-required attempts.
Visits to downstream leaves are interpreted together with upstream
outcomes and routing.

The planner considers leaves with sufficient observed support and uses
their local learning curves, failure trajectories, and downstream
consequences to select a bottleneck $b$.
For example, a stage can frequently meet its own completion condition
yet leave the next controller in states from which it rarely succeeds.
Such evidence motivates revisiting the handoff or skill boundary, even
when the upstream stage's local success rate is high.

\subsection{State Collection and Local Training}
\label{app:local-rollouts}

For each leaf $v$, a finite buffer $\mathcal{D}_v$ stores recent
action-required entry states encountered by the complete agent, together
with the context needed to initialize execution at that leaf.
Already satisfied entries are excluded.
The buffer therefore represents the situations in which the current
organization actually calls upon $\pi_v$ to act.

Given bottleneck $b$, local training samples an entry from
$\mathcal{D}_b$, restores the environment to that entry, and collects a
new rollout using the current controller and reward $r_b$.
Each restored entry initializes a fresh trajectory collected with the
current policy.
The controller retains its ordinary observation interface after
restoration.
This concentrates interaction on the bottleneck.

Fresh closed-loop rollouts remain interleaved with local learning.
Newly encountered entries refresh the finite buffers, while final task
outcomes reveal whether local progress benefits the complete agent.
When a controller or routing rule changes, these rollouts also expose
the resulting changes in downstream entry distributions.
Thus, local learning uses states reached by the agent, and the global
stream continually updates what those states are.

\subsection{Plateau Detection and Structural Proposals}
\label{app:structural-proposals}

In the block-based refinement procedure, structural reconsideration is triggered when
bottleneck success plateaus while failures persist. With RL enabled,
CoGrow first trains the bottleneck under its current skill definition.
In the without-RL ablation, the same evidence is collected through repeated
execution with unchanged controller weights: plateau denotes stagnation
of empirical skill success, and the policy-update step is omitted.
To detect a plateau, it averages local success rates over fixed-length
blocks of training epochs.
A block that strictly exceeds the best previous block mean resets the
no-improvement counter; ties do not reset it.
For bottleneck depth $d_b$, the patience in complete blocks is
\begin{equation}
    p(d_b)=p_0+2d_b,
    \label{eq:app-patience}
\end{equation}
where $p_0$ is the base patience.
After $p(d_b)$ blocks without improvement, persistent failures trigger
structural reconsideration.
The local-RL configuration uses $p_0=2$ and one training
epoch per block; thus depths $0$, $1$, and $2$ receive patience of
$2$, $4$, and $6$ complete blocks, respectively.
An unsplit root skill or a direct child of the root has $d_b=0$;
each additional nested level increments $d_b$.
Here a training epoch is a rollout-and-learning phase, not one PPO pass
over a minibatch. Numerical settings and domain specializations are
collected in Section~\ref{app:implementation-settings}; the RoboCasa review
schedule is specified in Section~\ref{app:RoboCasa-details}.

At this point, the planner uses the current tree, bottleneck evidence,
and memory to propose a change (Equation~\ref{eq:structural_proposal}).
\textsc{Keep} retains the organization for the next learning phase.
A structural proposal replaces the selected leaf with a local subtree,
specifying its child objectives, completion predicates, local rewards,
and controller initializations, along with a selector for conditional
composition.
The surrounding tree is retained.
The distinction between the two refinements is the source of difficulty:
\textsc{SeqAnd} separates successive behaviors within an invocation,
whereas \textsc{XOR} separates alternative behaviors across entry
contexts.

For a sequential refinement, the proposed intermediate boundaries should
define useful handoffs: completing $v_i$ should place the agent in a
state from which $v_{i+1}$ can pursue its objective.
For a conditional refinement, $f_v$ must select a child from information
available at entry.
For example, acquiring a resource and then using it is sequential
composition; choosing an acquisition strategy according to the current
inventory is conditional composition.
Further refinements can be applied recursively to the resulting leaves.

Before adapting controllers for a conditional refinement, CoGrow applies
the proposed selector to the observed entry contexts.
For an $\ell$-way split, let
\begin{equation}
    n_i = \sum_{h\in\mathcal{D}_b}
    \mathbf{1}\{f_b(h)=i\},
    \qquad i=1,\ldots,\ell,
    \label{eq:app-branch-count}
\end{equation}
where $h$ denotes the context stored with an entry.
Each entry must have a defined routing outcome, and every child must
satisfy $n_i\geq m$, where $m$ is the minimum branch-support threshold.
With $m=32$, a binary split
requires at least $64$ entries, with at least $32$ routed to each child.
Only proposals with sufficient observed support advance to controller
adaptation.

\subsection{Candidate Adaptation}
\label{app:candidate-validation}

Before testing a structural change, CoGrow retains the incumbent
$(\mathcal{T},\Theta)$ and creates a candidate training state for
$\mathcal{T}'$.
Here $\Theta$ includes policy and value-function parameters and their
optimizer state.
At candidate construction, unchanged skills inherit their existing training
state. In the shared-first-layer Full Craftax learner, the shared layers
are part of the candidate state and are updated during adaptation; the
saved incumbent retains its own parameters and optimizer state.
New or redefined skills are initialized from compatible existing
controller weights or the base controller specified by the proposal;
optimizer state is continued when resuming a compatible training problem
and initialized anew for a new skill by default. Language Table uses the
initialization in Appendix~\ref{app:language-table-details}: new child
policy heads inherit the parent parameters and Adam state.
The candidate tree is executable during adaptation: its affected
controllers train on the revised local objectives, and fresh execution
supplies their entry states and handoff evidence. Promotion subsequently
commits the resulting tree and controller state as the next complete agent.
Adaptation is checked at complete-block boundaries. Each affected skill's
phase ends when the depth-dependent no-improvement patience is exhausted
or its configured maximum number of phase blocks is reached; the remaining
run budget bounds the attempt. The comparison follows this adaptation
phase, using the settings in Sections~\ref{app:structural-proposals}
and~\ref{app:implementation-settings}.

After adaptation, CoGrow samples $N=256$ fresh task initial states
$\{s_0^{(j)}\}_{j=1}^{N}$. Both agents execute from each $s_0^{(j)}$
under the same interaction limit and task objective, producing paired
trajectories $(\tau_j,\tau_j')$ and $256$ episodes per agent. Trees
and controller parameters are held fixed during evaluation.
Let $R_{\mathrm{task}}(\tau)$ be the return of a complete trajectory;
for a success-rate objective, it is the indicator of final task
completion.
The two return estimates are
\begin{equation}
    \widehat{J}
    = \frac{1}{N}\sum_{j=1}^{N} R_{\mathrm{task}}(\tau_j),
    \qquad
    \widehat{J}'
    = \frac{1}{N}\sum_{j=1}^{N} R_{\mathrm{task}}(\tau_j').
    \label{eq:app-task-evaluation}
\end{equation}
\paragraph{Non-decreasing task-level acceptance.}
\begin{table*}[!t]
\centering
\caption{Local learning and refinement settings. Patience is measured in blocks of training epochs.}
\label{tab:CoGrow-control-settings}
\footnotesize
\renewcommand{\arraystretch}{1.15}
\begin{tabular}{@{}p{.34\linewidth}p{.59\linewidth}@{}}
\toprule
Quantity & Setting \\
\midrule
Base patience $p_0$ & $2$ non-improving complete blocks \\
Block length $B$ & $1$ training epoch \\
Short-block epoch budget & $524{,}288$ environment transitions \\
Depth-dependent patience & $p(d_b)=2+2d_b$ blocks \\
XOR branch support $m$ & $32$ observed entry contexts per child \\
Paired comparison size $N$ & $256$ fresh starts per agent, using the same initial states \\
Local/global rollout allocation & Approximately $90\%$ local and $10\%$ fresh \\
\bottomrule
\end{tabular}
\end{table*}

Promotion commits the proposed harness together with its adapted controllers.
A valid, adapted candidate is accepted when its measured complete-task
performance is at least that of the incumbent:
\begin{equation}
    \operatorname{Accept}(\widehat{J},\widehat{J}')
    =\mathbf{1}\{\widehat{J}'\geq\widehat{J}\}.
    \label{eq:app-acceptance}
\end{equation}
A lower mean triggers \textsc{Rollback}. This rule applies across domains
and admits ties, including $\widehat{J}'=\widehat{J}=0$.
Tie acceptance permits structural exploration during sparse-reward learning
before successful complete-task episodes appear. The promoted controllers
continue learning under the revised organization within the remaining budget.
The native task-success predicate is fixed across candidates; changing
local rewards or handoff predicates does not change the evaluation target.
Local stage outcomes remain diagnostic evidence for bottleneck identification
and refinement memory. Ordinary \textsc{LocalRL} trains under the current harness. Paired evaluation selects the next harness and~controllers.

For every accepted or rejected attempt, refinement memory $\mathcal{M}$
records the targeted skill, failure pattern, proposal, adaptation history,
task outcomes, local statistics, and \textsc{PROMOTE}/\textsc{ROLLBACK}
decision. Subsequent planner calls use this record to distinguish
unresolved bottlenecks from previously attempted changes.

\paragraph{Interaction accounting.}
The 800M Full Craftax budget counts all development-stage environment
transitions: ordinary learning, adaptation of every candidate (including
rejected candidates), both sides of candidate comparisons, and checkpoint
development evaluation. Rolling back a model or tree does not roll back
this cumulative counter. A paired comparison has $256$ initial states
and $512$ complete-task episodes; checkpoint selection uses $256$
development episodes per evaluated checkpoint. Each episode contributes
its actual executed transitions to the budget. The independent final
$1{,}024$-episode test per selected policy is the reporting stage described
in Section~\ref{app:craftax-details}.

\subsection{Implementation Settings}
\label{app:implementation-settings}

Table~\ref{tab:CoGrow-control-settings} summarizes the block-based local-learning
and refinement settings. Within this learning-rollout stream, approximately
$90\%$ of transitions are allocated to bottleneck-local training and $10\%$
to fresh closed-loop execution. Candidate-comparison and checkpoint-evaluation
transitions also count toward the total interaction budget. The local-learning
plateau criterion is described in Section~\ref{app:structural-proposals}.
RoboCasa uses the review schedule in Section~\ref{app:RoboCasa-details}.

Full Craftax uses $9{,}961{,}472$ transitions per training epoch with
$B=1$ and $p_0=2$, following the same depth-dependent plateau criterion
and local/global rollout allocation.

\paragraph{Controller architectures.}
Craftax policies consume the symbolic observation vector, augmented with the
same observable resource/entity offsets within radius 30 for all methods.
CoGrow's actor and critic are separate feed-forward
networks: each has three hidden layers of width $512$ with $\tanh$
activations. The actor outputs categorical logits over the environment's
discrete action set; the critic outputs one scalar value. Each network
has its own parameters.

In the Full Craftax skill-conditioned learner, the first actor layer is
shared across skills and the remaining two layers and action output
are skill-specific. The critic independently follows the same
shared-first-layer organization, with routing selecting the active
skill parameters.
All begin from random initialization, with orthogonal hidden-layer
weights (gain $\sqrt{2}$), zero biases, actor-output gain $0.01$, and
critic-output gain $1$. Refinement can copy the parent controller into
the new skill slots before learning their separate objectives.
For scale, the Full PPO learner collects $1024\times64=65{,}536$
transitions per update batch and uses four optimization epochs with
eight minibatches, i.e., $8192$ transitions per minibatch.

In Minecraft, neural leaf controllers are initialized from the same
pretrained STEVE-1 model~\citep{steve1}. The local checkpoint takes
$128\times128$ RGB observations through an IMPALA-style convolutional
encoder, followed by four recurrent Transformer blocks of width $2048$
with $16$ attention heads and a $256$-step attention memory. Its
convolutional channel multipliers are $(16,32,32)$ with width multiplier
$8$. The original action heads assign categorical probabilities to $8{,}641$ button combinations and $121$ discretized camera~actions.

A short leaf instruction is encoded by MineCLIP and the pretrained
text-to-visual prior into a $512$-dimensional condition, projected into
the policy. We use classifier-free guidance with scale $6$; in this
implementation the logits are $7\ell_{\mathrm{cond}}-
6\ell_{\mathrm{uncond}}$. Conditions are sampled at skill invocation
and actions are sampled stochastically. Distinct leaves request different
behaviors through their text conditions. Crafting, smelting, equipment
changes, and chest interactions use the shared GUI scripts.
The checkpoint also includes a pretrained value head.

Structural refinement is triggered when local bottleneck success plateaus
while execution failures persist. The planner uses inventory, observable
nearby entities/blocks, and execution history; selectors cannot read the
world seed or hidden start identifier. Candidate organizations undergo
controller adaptation and paired closed-loop comparison under the same
task budget, as described in Section~\ref{app:candidate-validation}.

\paragraph{Entry-state storage in Full Craftax.}
The active focus stores the latest valid frontier state for each parallel
environment in $1{,}024$ slots. New entries overwrite their slots; local
resets sample uniformly from valid slots, with fresh-task fallback when
empty. A focus or curriculum change clears the buffer, which is then
repopulated under the revised organization. Internal-entry replay uses
the same storage and validity mechanism.

\paragraph{Supported training controls.}
The Full Craftax update interface exposes the learning rate, discount
factor, GAE parameter, entropy coefficient, dense-reward scale, health
penalty, kill-progress scale, goal-completion bonus, inclusion of native
reward, frontier-reset probability, and use of internal skill-entry states.
The recorded updates cover these fields. All twelve retained CoGrow runs
keep the first-layer-shared MLP architecture described above; new skill
slots inherit compatible parent parameters. These controls provide a
defined adaptation interface, while the native task goal and final-test
criterion remain fixed. Comparison methods retain access to the reward
and training updates supported by their own interfaces.

\paragraph{Planner configuration and budget.}
The reference planner configuration is GPT-5.6
(model identifier \texttt{gpt-5.6-sol}) with reasoning effort
\texttt{xhigh}.\footnote{Model naming and reasoning-effort terminology
follow the \href{https://developers.openai.com/api/docs/models/gpt-5.6-sol}{OpenAI model documentation}.}
The model identifier is not pinned to a date-stamped snapshot.
Temperature and top-$p$ are not explicitly overridden, and no LLM
sampling seed is set. Calls return a JSON specification and a short
rationale; environment actions are handled by the executor.

A planner call denotes one top-level specification-generation or
revision request. All methods in the Minecraft main comparison and
organization ablation use \texttt{gpt-5.6-sol} with \texttt{xhigh}
reasoning under the same per-task development allocation. The planner
budget is one initial construction and at most two revision requests;
Lantern permits one additional revision for every method. This gives a
common cap of $29\times3+4=91$ specification requests over the 30-task
suite, excluding transport retries and earlier development pilots.
Controller-training and development-evaluation interaction budgets are
also matched per task. Each method applies its own update rules within
these shared limits; CoGrow triggers structural revisions on local
learning plateaus. Final evaluation freezes the developed artifacts and
makes \emph{zero} high-level LLM calls.

The Full Craftax runs use \texttt{gpt-6.1-sol} with \texttt{xhigh}
reasoning effort. Structural reviews are
triggered by local learning plateaus under the depth-dependent patience
rule in Section~\ref{app:structural-proposals}. At each triggered review,
the planner uses development outcomes and diagnostics to revise the
specification, shaping, and supported learning controls. After adapting the affected controllers, we compare the candidate and incumbent on paired fresh starts before promotion.

LLM token cost is incurred during development; frozen evaluation incurs
only environment and controller compute. A complete dollar total was
not retained. Token-metered cost is
$C=(p_{\mathrm{in}}T_{\mathrm{in}}+
p_{\mathrm{cache}}T_{\mathrm{cache}}+
p_{\mathrm{out}}T_{\mathrm{out}})/10^6$,
where the three token counts separate uncached input, cached input,
and billed output (including reasoning), and the prices are per million
tokens for the service tier used.

\section{Experimental Details}
\label{app:experimental-details}

This appendix describes the training and evaluation protocols for
Minecraft, Full Craftax, Language Table, and RoboCasa, in that order.
Unless otherwise stated, methods within each comparison
share the task definitions, evaluation conditions, and success criteria;
the following sections specify the development and evaluation budgets. In Minecraft and Craftax, every method may update
its controllers (including STEVE-1), skill specifications or executable
code, reward shaping, and supported training controls through its native
interface. This permission applies to the main-table baselines and to
Point, Chain, and Code. Each method chooses its updates within its own
representation. In Table~\ref{tab:minecraft-ablation}, Point, Chain, Code,
and full CoGrow use matched controller training. Only CoGrow w/o RL omits
policy updates, while retaining feedback-driven structural refinement.

\subsection{Minecraft}
\label{app:minecraft-details}

\paragraph{Environment and task construction.}
We use Minecraft~1.16.5 through MineStudio and construct a 30-task
mixed-start acquisition suite, divided evenly into Simple, Medium, and Hard
tiers. Simple tasks contain short dependency chains and limited resource
choice; Medium tasks span multiple observable resource or progress states;
Hard tasks additionally involve longer dependencies, alternative routes,
and occasionally combat. Each task is considered successful when the target
item appears in the agent's inventory.

Initial states vary the available ingredients, completed prerequisites,
nearby resources, entities, and useful chest contents. Task-appropriate
tools, crafting stations, and fuel are supplied where required. Environments
use a flat $17\times17$ spawn region populated with task-specific resources.
Compared methods use matched evaluation initial states, resource placements,
and episode interaction limits.

\paragraph{Controller and skill interface.}
All Minecraft methods initialize their controllers from the same STEVE-1
model~\citep{steve1}, using guidance scale~6 and stochastic text
conditioning. Physical behaviors are invoked through short textual skill
instructions, while crafting, smelting, equipment changes, and chest
interaction use a shared set of GUI skills. Both controller and GUI actions count toward the task budget.

CoGrow w/ RL adapts bottleneck controllers using PPO.
Goal completion is determined directly from the
observed inventory. The shared executor may skip already satisfied subgoals
and invoke prerequisite producers already represented in the current plan.
High-level selectors use only observable information, including inventory,
nearby entities and blocks, execution history, and skill outcomes.

\paragraph{Baseline planners.}
We adapt Plan4MC, JARVIS-1, XENON, DEPS, Optimus-1, Reflexion, and a
GPT-5.6 goal-only planner to the same MineStudio environment and STEVE-1
skill interface. All Minecraft planners, including BAR-static, PSN,
MineEvolve, and the organization-ablation variants, use
\texttt{gpt-5.6-sol} at \texttt{xhigh} reasoning effort.

Plan4MC leverages its precomputed task graph for goal-conditioned subgoal
decomposition. JARVIS-1 uses an adapted recipe and skill-chain prior.
XENON initializes planning from its released dependency knowledge.
DEPS follows the Describe--Explain--Plan--Select organization using the
disclosed task context. Optimus-1 uses its hierarchical dependency prior
with initially empty experience memory. Reflexion converts execution
feedback into verbal reflections stored in episodic memory to guide
subsequent planning attempts. The GPT-5.6 goal-only baseline receives
only the target item and the available skill interfaces, without an
explicit task decomposition.

These adaptations preserve the characteristic high-level organization of
each method while sharing the same controller initialization and execution
interface. Planning artifacts may be constructed or refined during
development according to each method's update mechanism; the resulting
artifact is then used for evaluation rollouts without modification within
the rollout batch.

BAR-static~\citep{du2025bar}, PSN~\citep{psn2026}, and
MineEvolve~\citep{xie2026mineevolve} retain their characteristic plan
representations and development procedures within the same training,
development-evaluation, and planner-call budgets as CoGrow. Their final
artifacts are evaluated under the common test protocol, with 32 episodes
for each of the 30 tasks.

\begin{table*}[!t]
\centering
\caption{Minecraft planner configurations. The methods use a common execution interface and share the same per-task budgets for training, development evaluation, and planner calls.}
\label{tab:minecraft-planner-configs}
\footnotesize
\renewcommand{\arraystretch}{1.12}
\setlength{\tabcolsep}{3pt}
\begin{tabular}{@{}>{\raggedright\arraybackslash}p{.26\linewidth}>{\raggedright\arraybackslash}p{.20\linewidth}>{\raggedright\arraybackslash}p{.46\linewidth}@{}}
\toprule
Methods & Planner / effort & Development procedure \\
\midrule
Plan4MC, JARVIS-1, XENON, DEPS, Optimus-1, Reflexion
& GPT-5.6-sol / xhigh & Method-specific priors and feedback procedures. \\
Goal-only / Point & GPT-5.6-sol / xhigh & Goal-conditioned single-skill specification. \\
BAR-static & GPT-5.6-sol / xhigh & Plan construction and revision within the common allocation. \\
PSN, MineEvolve & GPT-5.6-sol / xhigh & Method-specific plan revision using development feedback. \\
Chain, Code, CoGrow & GPT-5.6-sol / xhigh & Shared rollout feedback and representation-specific revisions. \\
\bottomrule
\end{tabular}
\end{table*}

\paragraph{CoGrow refinement.}
CoGrow begins from a coarse goal specification and triggers structural
refinement when local bottleneck success plateaus while failures persist.
Development feedback includes observed inventories, skill outcomes,
execution events, and failure information. CoGrow uses the common
per-task allocation: one initial specification and at most two revision
requests, with one additional revision for Lantern. All methods share
the corresponding controller-training and development-evaluation
budgets (Appendix~\ref{app:implementation-settings}). Final evaluation
uses the resulting artifacts with zero high-level planner calls.

\paragraph{Controlled comparisons in the six-task ablation.}
Point, Chain, Code, and full CoGrow all perform controller updates using
the same STEVE-1 initialization, controller-training protocol, and
interaction budget. Point keeps one skill for the task; its instruction,
shaping, and supported learning controls can be revised without changing
this fixed organization. Point can invoke the same shared crafting,
inventory, and hotbar GUI routines as the other variants, with all GUI
actions counted in the common interaction budget.
Chain revises a \textsc{SeqAnd} sequence, Code
rewrites a Python skill-selection program, and CoGrow refines
\textsc{SeqAnd}/\textsc{XOR} composition. Each has access to the associated
specification, shaping, and supported training-control updates; Chain,
Code, and CoGrow share execution feedback and the high-level revision
budget. All use common observation and GUI interfaces and matched test
conditions. CoGrow w/o RL retains structural refinement but omits policy
updates; it is the controller-learning ablation of the full method.

\begin{table*}[!t]
\centering
\caption{Minecraft ablations of skill organization and controller learning. Success is averaged over the six tasks in Table~\ref{tab:minecraft-ablation}.}
\label{tab:minecraft-ablation-design}
\footnotesize
\renewcommand{\arraystretch}{1.1}
\setlength{\tabcolsep}{3pt}
\begin{tabular}{@{}>{\raggedright\arraybackslash}p{0.22\linewidth}>{\raggedright\arraybackslash}p{0.39\linewidth}>{\raggedright\arraybackslash}p{0.18\linewidth}>{\raggedright\arraybackslash}p{0.12\linewidth}@{}}
\toprule
Variant & Skill organization during training & Policy updates & Success \\
\midrule
Point & Fixed single skill; its associated specification and learning controls remain revisable & Enabled & 4.2\% \\
Chain & Revisable linear \textsc{SeqAnd} sequence & Enabled & 53.6\% \\
Code & Revisable Python skill-selection program & Enabled & 55.7\% \\
Full CoGrow & Plateau-triggered \textsc{SeqAnd}/\textsc{XOR} refinement & Enabled & 67.7\% \\
CoGrow w/o RL & Feedback-driven \textsc{SeqAnd}/\textsc{XOR} refinement & Disabled & 56.8\% \\
\bottomrule
\end{tabular}
\end{table*}

The organization and policy-learning interventions are interpreted jointly
with the fixed-structure Craftax controls in
Section~\ref{app:spec-priors}.

\paragraph{Main comparison and dedicated ablation.}
Table~\ref{tab:minecraft-main} compares the final agents produced by the
development procedures in Table~\ref{tab:minecraft-planner-configs} under
the same planner model and per-task development budgets, using common
STEVE-1 initialization, observation and execution interfaces, matched
test initializations, and episode interaction limits.
Table~\ref{tab:minecraft-ablation} reports the six-task organization and
RL study. The Point and CoGrow rows use the corresponding task results
in Appendix~\ref{app:task-specific-success-rates}; Chain and Code are
the additional organization ablations. The six-task averages use only
the six displayed tasks, whereas the thirty-task macro-average uses
all tasks in the suite.

\paragraph{Execution and evaluation.}

Direct skill execution uses the timeout associated with the active skill.
Missing-material recovery receives an attempt budget of at least 1,800
environment steps, increased to 3,200 steps for iron ore when sufficient
episode budget remains.

Development and final testing use disjoint environment-seed sets.
Planning artifacts are constructed and refined during development,
then frozen for final evaluation on the test seeds.
The main Minecraft comparison uses 32 test episodes per task.
Task variants and test initializations are matched across compared
methods, and success rates are computed directly from task completion
over these episodes.
Tier averages assign equal weight to all ten tasks in each tier.

\paragraph{Evidence under the shared controller starting point.}
All methods face the same STEVE-1 initialization, long task dependencies,
and resource constraints. Under these conditions, CoGrow improves the
30-task average from $53.6\%$ to $58.6\%$, a $5.0$-point absolute and
$9.3\%$ relative gain. The dedicated study further shows $67.7\%$ versus
$55.7\%$ for Code and $56.8\%$ without controller updates. These gains
across the main comparison and complementary ablations support the benefit
of adapting skill organization together with controller capabilities.
Table~\ref{tab:ppo-settings} reports the optimization settings.

\subsection{Full Craftax}
\label{app:craftax-details}
\label{app:craftax-curves}

\paragraph{Environment and training budget.}
We evaluate four long-horizon goals in Full Craftax~\citep{craftax}:
CollectDiamond, EnterDungeon, UnlockGnomishLadder, and EnterGnomishMines.
The comparison retains checkpoints within the 800M total budget for development interactions,
with low-level policies initialized from random weights. Final performance is evaluated from fresh task initializations
using the native success criterion of each goal.

Table~\ref{tab:ppo-settings} summarizes the initial optimization settings
of the CoGrow PPO learner. The Minecraft column gives the settings for targeted adaptation of bottleneck controllers. The released baselines retain their respective
learner configurations; PPO-RNN uses a recurrent policy and PQN uses its
native learner.

\begin{table*}[!t]
\centering
\caption{Initial PPO settings for CoGrow across the four environments.}
\label{tab:ppo-settings}
\footnotesize
\setlength{\tabcolsep}{3.8pt}

\begin{tabularx}{\linewidth}{@{}>{\raggedright\arraybackslash}p{.24\linewidth}*{4}{>{\centering\arraybackslash}X}@{}}
\toprule
Setting & Full Craftax & Minecraft & Language Table & RoboCasa \\
\midrule
Parallel environments & 1,024 & 32 & 32 & 4 \\
Rollout batch & 65,536 transitions & 128 episodes per expert & 8,192 transitions & 1,024 transitions \\
PPO epochs & 4 & 2 & 10 & 6 \\
Minibatching & 8,192 steps & up to 5,120 steps ($40\times128$) & 4,096 steps & 256 steps \\
Gradient accumulation & -- & 16 minibatches & -- & -- \\
Learning rate & $2\times10^{-4}$ & $2\times10^{-5}$ & $3\times10^{-4}$ & $3\times10^{-4}$ \\
Discount $\gamma$ & 0.99 & 0.999 & 0.99 & 0.99 \\
GAE $\lambda$ & 0.8 & 0.95 & 0.95 & 0.95 \\
PPO clipping & 0.2 & 0.2 & 0.2 & 0.2 \\
Entropy coefficient & 0.01 & 0 & 0 & 0.001 \\
Pretrained-policy KL coefficient & 0 & 0.2 & 0 & 0 \\
\bottomrule
\end{tabularx}
\end{table*}

\paragraph{Task specifications and adaptation.}
The human-designed prior (Weak-prior PPO) is a single-skill PPO agent
with initial achievement-bonus shaping. It retains that single-node
organization while training its policy and allowing reward-shaping and
supported training-control updates. The strong prior supplies SCALAR's
prescribed skill decomposition for Full Craftax:
the Diamond skill chain for CollectDiamond and prefixes of the Gnomish
chain for the other goals. ``Strong Prior'' in the tables and ``SCALAR''
in the curve legends designate this same SCALAR-derived prior condition.
Its structural interface is the supplied skill chain, with a learned
policy assigned to each prescribed skill. These labels identify the supplied prior and
structural organization. Policy learning and method-supported shaping and
training-control adjustments remain permitted within that organization.

The retained Strong Prior configuration trains these prescribed skills
with SCALAR's PPO learner and frontier checkpointing. It uses width-$512$
networks with one shared layer and skill-specific subsequent layers,
$1{,}024$ environments, $64$ rollout steps, four PPO epochs, eight
minibatches, and an initial learning rate of $2\times10^{-4}$.
Frontier restoration is enabled with probability $0.9$; progressive
curriculum advancement uses a skill-success threshold of $0.3$, with
per-skill balancing enabled. These settings apply across the four goals
and three seeds. Thus this condition learns a prescribed multi-skill
organization using skill-entry states, alongside CoGrow's learned
boundaries and routing.

CoGrow starts from a single broad leaf and revises its skill organization
and associated shaping using execution feedback. CollectDiamond uses
specification-based shaping; the other goals combine environment reward
with task-specific specification reward. Evaluation uses the native
achievement criterion for each goal.

\paragraph{Comparison methods.}
We compare with PPO~\citep{ppo}, PQN~\citep{pqn}, PPO-RNN,
ARM-FM~\citep{armfm}, Voyager~\citep{voyager}, the human-designed prior,
and the SCALAR-derived skill prior~\citep{scalar}.
ARM-FM and Voyager use task-specific adaptations to the Full Craftax
learner. All methods, including PPO, PQN, PPO-RNN, ARM-FM, Voyager,
Weak-prior, and SCALAR, use the same observation setting as CoGrow:
the symbolic observation vector augmented with resource/entity offsets
within radius 30.

\paragraph{Checkpoint selection and evaluation.}
For each method, task, and training seed, checkpoint selection uses
256 fresh-start development episodes within the 800M total budget for development interactions.
The highest raw development success rate selects the checkpoint, with
the earliest checkpoint selected on a tie. Its independent test comprises
1,024 fresh-start episodes. Table~\ref{tab:craftax-full} reports the mean
across three training seeds, and Avg. is the unweighted mean of the four
unrounded task means. The comparison contains 96 method--task--seed tests.

The retained runs preserve their original learning-rate schedules,
including 1B schedules for SCALAR, PPO-RNN, and some replacement baseline
runs. Reported checkpoints satisfy the 800M total interaction budget.
The three SCALAR Diamond runs use the corrected Full Craftax prerequisite
chain.

\begin{table*}[t]
\centering
\caption{Held-out success (\%) for each Full Craftax training seed. The unrounded seed results give the task means in Table~\ref{tab:craftax-full}.}
\label{tab:craftax-seed-tests}
\footnotesize
\setlength{\tabcolsep}{4pt}
\renewcommand{\arraystretch}{1.05}
\begin{tabular}{@{}lcrrrr@{}}
\toprule
Method & Seed & Diamond & Dungeon & Gnomish Ladder & Gnomish Mines \\
\midrule
PPO & 0 & 6.54 & 48.14 & 1.27 & 0.10 \\
 & 1 & 7.91 & 49.80 & 1.07 & 0.10 \\
 & 2 & 7.13 & 46.78 & 0.59 & 0.00 \\
\addlinespace[3pt]
PQN & 0 & 6.05 & 53.32 & 0.29 & 0.00 \\
 & 1 & 4.88 & 53.91 & 0.29 & 0.00 \\
 & 2 & 6.84 & 52.54 & 0.49 & 0.00 \\
\addlinespace[3pt]
PPO-RNN & 0 & 10.35 & 83.30 & 0.00 & 0.00 \\
 & 1 & 13.48 & 79.49 & 0.10 & 0.00 \\
 & 2 & 11.72 & 73.73 & 0.00 & 0.00 \\
\addlinespace[3pt]
Voyager & 0 & 2.34 & 73.93 & 2.83 & 0.00 \\
 & 1 & 1.86 & 75.59 & 0.88 & 0.10 \\
 & 2 & 2.73 & 62.70 & 0.29 & 0.00 \\
\addlinespace[3pt]
ARM-FM & 0 & 10.16 & 71.00 & 3.22 & 0.10 \\
 & 1 & 6.84 & 73.93 & 4.30 & 0.00 \\
 & 2 & 15.33 & 63.77 & 2.64 & 0.00 \\
\addlinespace[3pt]
Weak-prior PPO & 0 & 5.76 & 50.88 & 0.39 & 0.10 \\
 & 1 & 6.25 & 50.88 & 0.68 & 0.00 \\
 & 2 & 7.81 & 50.00 & 0.10 & 0.00 \\
\addlinespace[3pt]
Strong Prior & 0 & 11.23 & 38.87 & 9.77 & 0.59 \\
 & 1 & 12.60 & 35.35 & 8.20 & 1.56 \\
 & 2 & 12.21 & 39.36 & 10.25 & 1.56 \\
\addlinespace[3pt]
CoGrow & 0 & 21.19 & 87.89 & 14.45 & 14.36 \\
 & 1 & 30.66 & 89.55 & 42.77 & 23.24 \\
 & 2 & 21.19 & 92.77 & 33.11 & 10.35 \\
\bottomrule
\end{tabular}
\end{table*}

\subsection{Language Table}
\label{app:language-table-details}
\label{sec:language-table}

\begin{table}[t]
\centering
\caption{Language Table success (\%) on fresh episodes. Fixed PPO retains its initial skill specification, and SAC provides an off-policy RL baseline. Bold marks the best result on each task.}
\label{tab:language-table}
\footnotesize
\setlength{\tabcolsep}{2pt}
\renewcommand{\arraystretch}{1.13}
\begin{tabular*}{\linewidth}{@{\extracolsep{\fill}}lrrr@{}}
\toprule
Task & Fixed PPO & SAC & CoGrow \\
\midrule
BlockToAbsolute & 0.00 & 0.52 & \textbf{2.60} \\
BlockToBlock    & 0.00 & 0.00 & \textbf{3.65} \\
BlockToReloc    & 2.60 & 0.52 & \textbf{6.77} \\
SeparateBlocks  & \textbf{85.42} & 27.60 & 81.77 \\
\bottomrule
\end{tabular*}
\end{table}

\begin{figure*}[!tp]
\centering
\includegraphics[width=.96\linewidth,trim=8bp 47bp 3bp 6bp,clip]{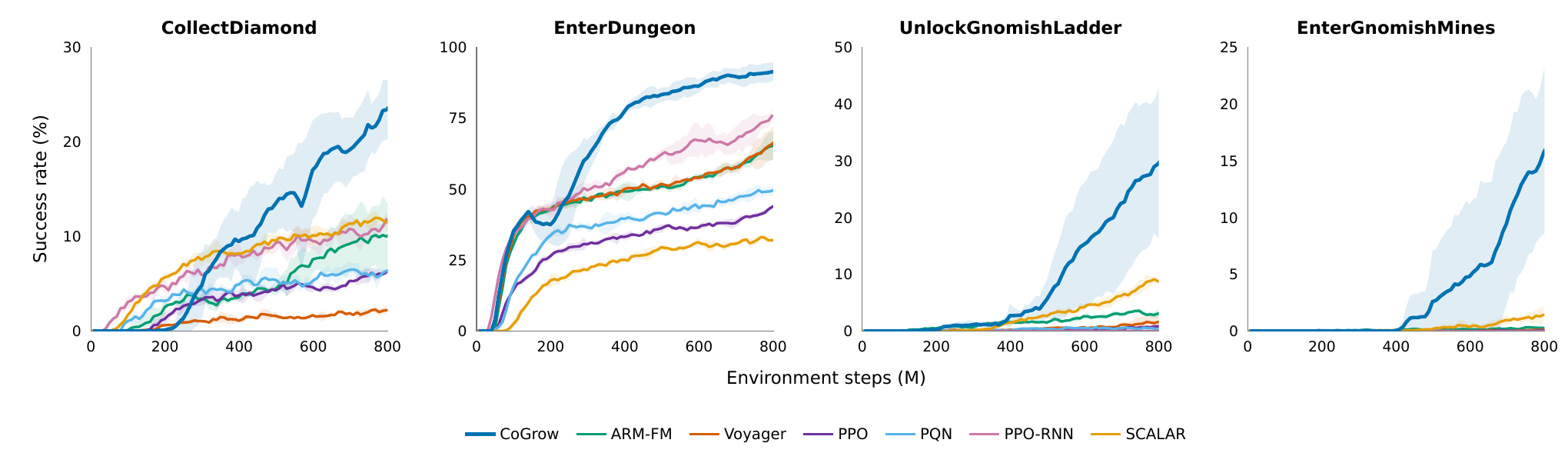}\par
\includegraphics[scale=.75,trim=241bp 15bp 209bp 261bp,clip]{figures/craftax_full.pdf}
\caption{\textbf{Development success across four Full Craftax goals.} The baselines include general RL methods and agents with structured skills. Shading shows one sample standard deviation across seeds.}
\label{fig:craftax-full-curves}
\medskip
\includegraphics[width=.96\linewidth,trim=8bp 47bp 3bp 6bp,clip]{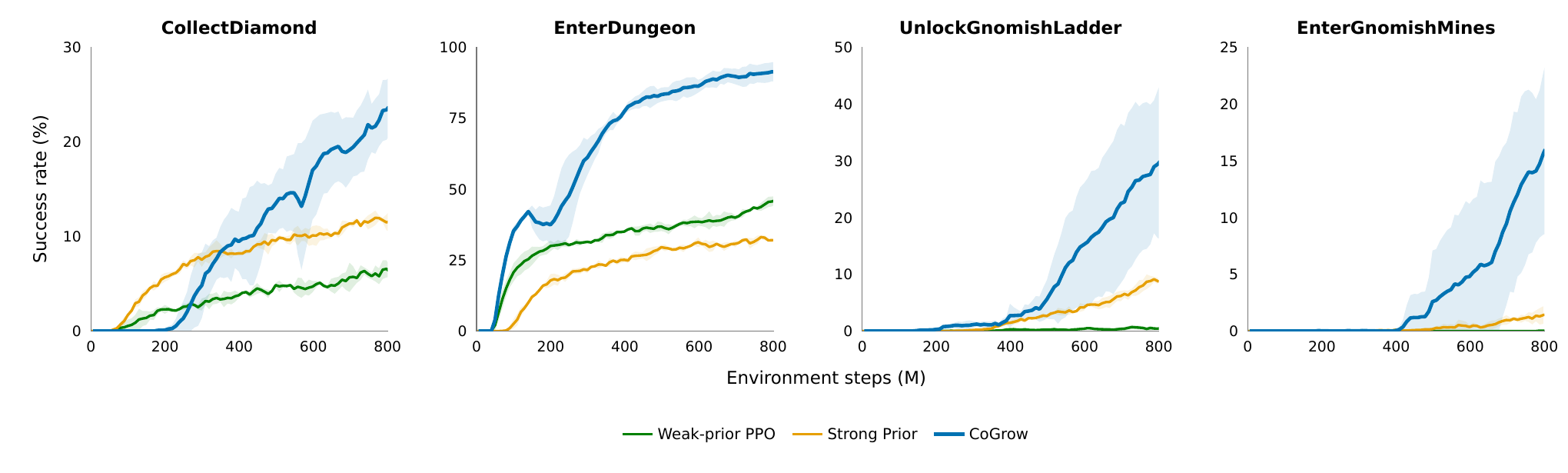}\par
\includegraphics[scale=.75,trim=346bp 15bp 292bp 261bp,clip]{figures/craftax_prior.pdf}
\caption{\textbf{Development success with adaptive and fixed skill organizations.} Weak-prior PPO keeps a single skill with an initial achievement bonus. SCALAR supplies a fixed sequence of skills. Shading shows one sample standard deviation across seeds.}
\label{fig:craftax-full-evolution}
\end{figure*}

Figures~\ref{fig:craftax-full-curves} and~\ref{fig:craftax-full-evolution} show fresh-start development success within the 800M-interaction budget. The gap between CoGrow and the fixed priors on the two Gnomish goals emerges late in training.
For each seed, we smooth fresh-start development success with a causal exponentially weighted moving average (EWMA) with a 20M-step half-life. We then compute the mean and sample standard deviation across the three seeds over their common recorded range.
The table reports raw independent-test outcomes.
Table~\ref{tab:craftax-seed-tests} reports the corresponding independent
test success rates for each training seed, using the same selected
checkpoints and held-out episodes.

\paragraph{Environment and observations.}
We compare CoGrow, fixed-specification PPO, and SAC~\citep{sac} on four Language Table~\citep{languagetable} tasks. The Language Table experiments use the official simulator and native
task-success predicates. Policies receive a fixed normalized
31-dimensional geometric observation containing block poses, end-effector
coordinates, source and target identities, and target geometry. Policies are
initialized from random weights, and the phase-conditioned policy has width
128.

Training uses the native success reward together with distance-based shaping.
PPO uses the Language Table settings in Table~\ref{tab:ppo-settings}, with
256 rollout steps per environment.

\paragraph{Adaptive organization.}
The fixed-specification PPO baseline and CoGrow begin from the same single-leaf
task specification and randomly initialized PPO policy. The fixed baseline
retains this specification throughout training. CoGrow may split an
active skill, revise its associated shaping, and reorganize the task into at
most three leaves. Newly created child policy heads inherit the parent
parameters and Adam optimizer state. For example, pushing a block to a target can be divided into approaching the block, aligning for a push, and moving it to the target.

\paragraph{Evaluation.}
Each method uses three training seeds and a common 10M-transition training
budget. At the common 9.961M-step checkpoint, each seed is evaluated on
64 fresh episodes, giving 192 evaluation episodes per method and task.
The SAC reference uses the same state representation, transition budget,
and evaluation protocol.

Learning curves are smoothed independently for each seed using a causal
EWMA with a 1M-step half-life. Solid curves report the mean across seeds,
shading shows one sample standard deviation, and tabulated results are
computed directly from raw evaluation outcomes.

\begin{figure}[tbp]
\centering
\includegraphics[width=\columnwidth]{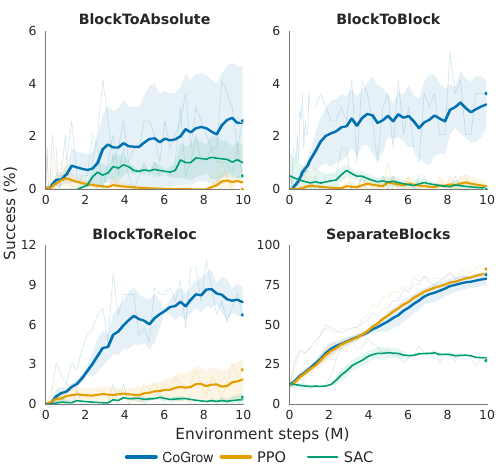}
\caption{\textbf{Success during training on four Language Table tasks.} Lines show mean evaluation success across three seeds, and shading shows one standard deviation.}
\label{fig:language-table-curves}
\end{figure}

\paragraph{Results.}
CoGrow achieves the highest success on three of the four tasks (Table~\ref{tab:language-table}). Among these tasks, the largest gain over fixed-specification PPO is on BlockToReloc, where success rises from 2.60\% to 6.77\%. Success remains low on all three, ranging from 2.60\% to 6.77\% for CoGrow. On SeparateBlocks, the fixed specification achieves 85.42\%, compared with 81.77\% for CoGrow. Figure~\ref{fig:language-table-curves} shows how these differences develop during training. Each table entry aggregates fresh evaluation episodes across three training seeds. Appendix~\ref{app:language-table-details} gives the evaluation protocol.

\subsection{RoboCasa}
\label{app:RoboCasa-details}
\begin{figure*}[!t]
\centering
\includegraphics[width=.82\textwidth]{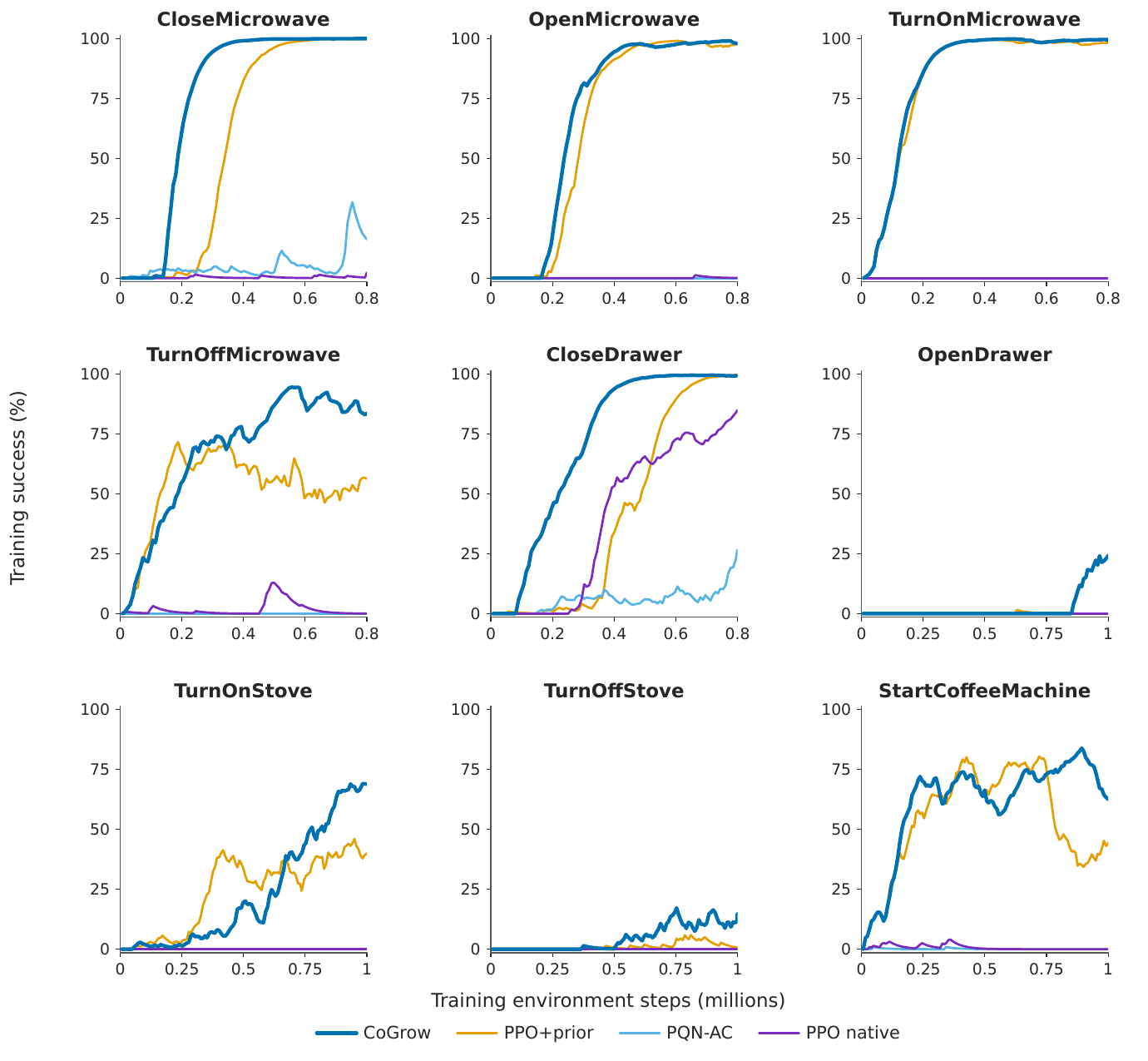}
\caption{\textbf{Training success on each RoboCasa task.} PPO and PQN-AC use the native reward, and PPO+prior adds fixed task-specific shaping. The final values appear in Table~\ref{tab:RoboCasa-200k}.}
\label{fig:RoboCasa-curves}
\end{figure*}

\paragraph{Training setup.}
We train a separate policy for each task using layout/style $(1,1)$
and training seed~0. CoGrow starts with four parallel environments. On
CloseMicrowave, TurnOnMicrowave, CloseDrawer, and
StartCoffeeMachine, training later uses eight environments while
keeping the rollout length at 1,024 transitions. CoGrow trains its controllers with PPO and
can revise skill specifications, shaping rewards, and learner settings
in response to execution feedback. PPO+prior uses fixed task-specific
reward shaping. PPO and PQN-AC, our continuous-action adaptation of
PQN, train on the native reward. The observation and action spaces and
the episode horizons are described in Section~\ref{app:RoboCasa-environment}.

\paragraph{Planner reviews.}
CoGrow schedules reviews at rollout boundaries. For example, on
OpenMicrowave and TurnOffStove the planner first reviews
the run at 32,768 steps. The default intervals for subsequent reviews
are 32,768 and 65,536 steps, respectively; the planner can shorten or
lengthen the interval based on training progress.

\paragraph{Training success.}
For the four microwave tasks and CloseDrawer, we compare all
methods through 800k environment steps. For OpenDrawer,
TurnOnStove, TurnOffStove, and StartCoffeeMachine,
we compare through one million steps. In each 8,192-step bin, we divide
the number of successful training episodes by the number of episodes
that ended in the bin. We assign each observation to the step of its
last episode and smooth the series with an exponential moving average
with a half-life of 32,768 environment steps.
Table~\ref{tab:RoboCasa-200k} reports the last value of each curve in
Figure~\ref{fig:RoboCasa-curves}.

Figure~\ref{fig:RoboCasa-curves} shows how training success develops on the nine kitchen tasks. On OpenMicrowave, CoGrow improves earlier than PPO+prior, and both reach about 98\% by 800k steps. Both methods learn to close the drawer. Only CoGrow makes sustained progress on opening it, reaching 24.14\% at one million steps. Turning the stove off remains difficult even with a fixed reward prior. CoGrow reaches 14.73\% on that task, compared with 0.68\% for PPO+prior.

\subsection{Experimental Coverage}
\label{app:spec-priors}
\label{app:spec-interface}

\paragraph{Prior conditions.}
CoGrow starts from a single leaf with the task-level completion predicate
and an initial shaping reward. Weak-prior PPO retains a single-node
organization while learning its policy and permitting reward adaptation;
its achievement bonuses specify the initial shaping. Strong Prior supplies
SCALAR's prescribed multi-skill decomposition, with trained skill policies,
supported shaping and training-control updates, and frontier restoration.
``Strong Prior'' in the tables and ``SCALAR'' in the curves refer to the
same condition. Table~\ref{tab:spec-priors} summarizes the updates permitted for each skill organization.

\begin{table*}[!t]
\centering
\caption{Fixed and adaptive skill organizations in Full Craftax. Each method can update its policy, rewards, and supported training controls.}
\label{tab:spec-priors}
\footnotesize
\renewcommand{\arraystretch}{1.12}
\setlength{\tabcolsep}{3pt}
\begin{tabular}{@{}>{\raggedright\arraybackslash}p{.21\linewidth}>{\raggedright\arraybackslash}p{.42\linewidth}>{\raggedright\arraybackslash}p{.31\linewidth}@{}}
\toprule
Setting & Supplied prior & Permitted adaptation \\
\midrule
Weak-prior PPO
  & Single fixed skill; initial achievement-bonus shaping
  & Policy and supported reward/control updates \\
Strong Prior (SCALAR)
  & Prescribed skill decomposition adapted to Full Craftax
  & Policy and supported reward/control updates within that decomposition \\
CoGrow
  & Coarse executable specification; one broad leaf
  & Skill structure, shaping, supported controls, and policy learning \\
\bottomrule
\end{tabular}
\end{table*}

\paragraph{Organization adaptation with controller learning enabled.}
The Craftax comparison directly tests retaining a coarse skill or supplying
a reasonable multi-skill decomposition while continuing policy learning
and allowing reward adaptation. Within the common 800M budget, CoGrow
achieves $40.13\%$ average success versus $14.40\%$ for Weak-prior PPO and
$15.13\%$ for Strong Prior, with higher success on all four goals
(Table~\ref{tab:craftax-full}). Strong Prior additionally supplies
frontier restoration, so this comparison includes a trained multi-skill
system that permits reward adaptation and uses local entry-state training. In Minecraft,
Point retains the initial single-skill organization; Chain and Code adapt
alternative organizations under matched controller training and development
budgets. Their $4.2\%$, $53.6\%$, and $55.7\%$ success rates, compared with
CoGrow's $67.7\%$, test both retaining the coarse starting organization and
changing how the evolving skills are represented
(Table~\ref{tab:minecraft-ablation}).

\paragraph{Controller learning within adaptive organization.}
The complementary CoGrow w/o RL intervention retains structural refinement
from the same initial specification and disables policy updates.
Enabling controller learning raises success from $56.8\%$ to $67.7\%$.
The refinement rules remain the same; improved controllers change the
execution evidence that guides subsequent refinements. Differences in
later skill boundaries are therefore the intended feedback path from
controller learning to the planner.

\paragraph{Budget-matched evidence for the coupled learner.}
Candidate adaptation draws from the same finite interaction allowance as
ordinary policy learning. All adaptation rollouts, rejected candidates,
paired comparisons, and development evaluations count toward that allowance
(Appendix~\ref{app:candidate-validation}). The fixed-organization controls
continue training within the same total budget, with their supported reward
and training-control updates. The reported comparisons therefore evaluate
how effectively the full learning process uses a common budget: continuing
to optimize a coarse or prescribed organization, or jointly adapting the
organization and its controllers. The incumbent--candidate comparison
selects the next training state; the independent complete-task tests and
complementary ablations establish the empirical advantage of the coupled
learning process.

\paragraph{Completeness for the core claim.}
Together, these experiments cover all four alternatives addressed by the
central claim: retaining a coarse skill, supplying a fixed multi-skill
organization, using alternative adaptive representations, and refining
structure without controller learning. They establish the advantage of
jointly adapting the executable skill interface and its controllers over
these alternatives. Skill objectives, handoff predicates, and associated
learning rewards form that interface; reward and supported training-control
updates are also available to the comparison methods.

\paragraph{Local executable boundaries.}
For a leaf $v$, the completion predicate determines when control is handed
to the next skill,
\begin{equation}
    c_v:h_t\mapsto\{0,1\},
\end{equation}
where $h_t$ contains the observations and execution state exposed by the
task adapter. When the controller is trainable, a leaf may additionally
define a local reward
\begin{equation}
    r_v:(h_t,a_t,h_{t+1})\mapsto\mathbb{R}.
\end{equation}
Completion and reward have different roles: the former defines an executable
handoff, whereas the latter provides a learning signal within the active
control problem.

A sequential refinement is useful when one behavior should produce a
specific state from which another behavior can proceed. A conditional
refinement is useful when distinct observed entry contexts require different
routes. For an \textsc{XOR} node entered at time $t_j$, the selector has the
form
\begin{equation}
    f_v:h_{t_j}\mapsto\{0,\ldots,\ell-1\}.
\end{equation}
The selector is evaluated once at subtree entry.

The planner bases these changes on execution evidence associated with the
current leaves, including whether a leaf is reached, whether it completes or
times out, the state observed at entry and handoff, and the final task
outcome. In the block-based refinement procedure, the local success history determines
whether performance has plateaued at the selected bottleneck.
Structural refinement is triggered only when this plateau criterion is met
and failures persist.

Section~\ref{app:evolution-cases} traces one such tree in Craftax.
The planner prompts appear in Appendix~\ref{app:planner-prompts}.

\subsection{Comparison with Related Work}
\label{app:related-skill-frameworks}

\paragraph{SCALAR: fixed decomposition and execution order.}
SCALAR's refinement operates within predefined skills, and its evaluated
controllers execute them in a fixed order
\citep[Sections~4.2--4.4 and Appendix~B.5]{scalar}.
This restricts the structural response to persistent failure: correcting
an operator's requirements does not split that operator into new
controllers with distinct intermediate objectives or conditional routes.
CoGrow can replace a stalled leaf with a \textsc{SeqAnd} or \textsc{XOR} subtree, thereby
changing the granularity and routing of the executable control problem,
and train the affected controllers on the resulting boundaries.

\paragraph{CODE-SHARP: selecting mutations by local skill success.}
CODE-SHARP evaluates existing-skill mutations with the current policy,
without retraining for the comparison, and accepts improvements in that
skill's success rate~\citep[Section~2.4]{code_sharp}.
Consequently, this selection criterion cannot measure gains that emerge
only after controller relearning and does not verify that a local
improvement benefits downstream task completion.
CoGrow adapts the affected controllers before comparing candidate and
incumbent on matched fresh-start complete-task episodes. This comparison measures task success with the revised structure and its adapted controllers.

Like most approaches discussed in the related work, these methods
refine individual skills without adaptively reorganizing them as
controller capabilities evolve. This can limit performance when the
existing decomposition becomes a bottleneck. Persistent failures can prompt CoGrow to revise skill boundaries and execution routes as its controllers learn.

\section{Planner Prompts}
\label{app:planner-prompts}
\label{app:skill-generation-prompts}
The following templates express the planner instructions for initialization,
plateau-triggered refinement, and candidate selection. Task descriptions,
interface definitions, execution evidence, and memory are filled from the
current training state at each call.

\begin{prompt}[width=\columnwidth,title={Skill Initialization Prompt}]
You are the high-level planner of an embodied agent. Construct an executable
control tree for the supplied task using the available controllers and
tools.

\textbf{Task context.} You receive the task goal, observable state and action
interfaces, available controllers and GUI routines, interaction limits, and
the native task-success criterion.

\textbf{Instructions.} Start with a coarse skill that expresses the task
objective. For each leaf, specify its goal, controller or tool, executable
completion predicate, local training reward, and interaction horizon.
Use only observable information. Distinguish the condition that transfers
control from the reward that trains the skill. Preserve the native
complete-task success criterion.

\textbf{Response.} Return an executable JSON tree specification and a short
rationale. Assign stable skill identifiers so that subsequent training and
refinement can refer to the same controllers.
\end{prompt}

\begin{prompt}[width=\columnwidth,title={Bottleneck Refinement Prompt}]
You are revising the current control tree after success at the selected
bottleneck has plateaued and execution failures persist.

\textbf{Evidence.} You receive the current tree, bottleneck skill, local
learning history and patience status, recent skill-entry states, successful
and failed trajectories, downstream handoff outcomes, and memory of earlier
proposals and evaluations.

\textbf{Decision.} Choose Keep, SeqAnd, or XOR. Keep the current organization
when the evidence does not support a useful change. Use SeqAnd when the
bottleneck contains successive behaviors with distinct handoffs. Use XOR
when observable entry conditions require different strategies.

\textbf{Candidate specification.} Replace only the selected leaf. Define
each child's goal, controller initialization, completion predicate, reward,
and horizon. Order sequential children explicitly. For XOR, provide an
executable selector evaluated at entry; every child must have sufficient
observed support, with at least 32 entry contexts per child. Preserve
unaffected controllers and their training state. Revise shaping or learning
controls through the supported interfaces listed in
Appendix~\ref{app:implementation-settings}.
Keep the task-level objective unchanged.

\textbf{Response.} Return the action, revised executable JSON specification, and
a short explanation linking the change to the observed failure. Identify
the controllers that must adapt before matched complete-task evaluation.
\end{prompt}

\begin{prompt}[width=\columnwidth,title={Candidate Selection Prompt}]
Compare the incumbent with the candidate after the affected controllers
have adapted, using complete-task success estimates from the same 256 fresh
initial states and the same native task-success predicate and interaction
limit. Return Promote when the candidate's mean success is greater than
or equal to the incumbent's, including a zero--zero tie; otherwise return
Rollback (Appendix~\ref{app:candidate-validation}). Record the proposal,
adaptation history, paired task outcomes, local diagnostics, and decision
in refinement memory to inform subsequent training and refinement.
\end{prompt}

\onecolumn
\section{Minecraft Task Suite}
\label{app:minecraft-tasks}

We evaluate on 30 Minecraft item-acquisition tasks, with ten tasks in
each of three difficulty tiers. Each task specifies a target item and
an interaction budget in environment frames. An episode succeeds when the agent acquires the target item.

Table~\ref{tab:minecraft-tasks} lists all tasks, their interaction
budgets, and their objectives. Simple tasks typically involve a short
gathering or crafting sequence. Medium tasks may require the agent to
obtain several missing ingredients, prepare tools, or gather resources
through direct interaction. Hard tasks typically combine these
requirements into longer acquisition and crafting chains.

\par\medskip\noindent\begin{minipage}{\linewidth}
\centering
\captionsetup{skip=3pt}
\captionof{table}{Minecraft item-acquisition tasks.
The frame budget is the maximum number of environment frames per episode.}
\label{tab:minecraft-tasks}
\fontsize{8}{9.2}\selectfont
\setlength{\tabcolsep}{3pt}
\renewcommand{\arraystretch}{1.07}
\begin{tabularx}{\linewidth}{@{}p{.045\linewidth}p{.19\linewidth}rX@{}}
\toprule
ID & Task & Frame budget & Objective \\
\midrule
\multicolumn{4}{@{}l}{\textbf{Simple}} \\
S01 & Crafting Table & 2000 &
Craft a table from wood or prepared materials, or retrieve one from a nearby container. \\
S02 & Red Wool & 1200 &
Obtain white wool if needed and dye it red. \\
S03 & Torch & 1000 &
Obtain coal and a stick, then craft a torch. \\
S04 & Lever & 1000 &
Obtain cobblestone and a stick, then craft a lever. \\
S05 & Pumpkin Pie & 1400 &
Collect the required food ingredients and craft a pumpkin pie. \\
S06 & Painting & 1800 &
Obtain wool and enough sticks from wood to craft a painting. \\
S07 & Bread & 1800 &
Obtain wheat and craft bread. \\
S08 & Bucket & 2000 &
Obtain three iron ingots, mining and smelting if needed, and craft a bucket. \\
S09 & Iron Nugget & 1600 &
Obtain iron and convert it into at least one iron nugget. \\
S10 & Red Carpet & 1600 &
Obtain wool, dye it red, and craft red carpet. \\
\midrule
\multicolumn{4}{@{}l}{\textbf{Medium}} \\
M01 & White Bed & 2000 &
Obtain any missing wool or wood and craft a white bed. \\
M02 & Redstone Torch & 2200 &
Obtain redstone and wood, preparing tools if needed, and craft a redstone torch. \\
M03 & Item Frame & 3000 &
Obtain leather and wood, make sticks, and craft an item frame. \\
M04 & Book & 3000 &
Obtain leather and sugar cane, make paper from the cane, and craft a book. \\
M05 & Shield & 3600 &
Obtain wood and iron, mining or smelting if needed, and craft a shield. \\
M06 & White Bed (Wool + Wood) & 3000 &
Gather both wool and wood through direct interaction, then craft a white bed. \\
M07 & Cartography Table & 3800 &
Obtain paper and wood from the environment and craft a cartography table. \\
M08 & Tripwire Hook & 3800 &
Obtain iron and wood, reserving both a plank and a stick to craft a tripwire hook. \\
M09 & Loom & 3400 &
Obtain string and wood through gathering, containers, cobwebs, or combat, and craft a loom. \\
M10 & White Banner & 3800 &
Obtain multiple units of wool and enough wood to craft a white banner. \\
\midrule
\multicolumn{4}{@{}l}{\textbf{Hard}} \\
H01 & Lantern & 2600 &
Obtain iron nuggets and a torch, then craft a lantern. \\
H02 & Bookshelf & 4200 &
Gather materials for books and wooden planks, then use both to craft a bookshelf. \\
H03 & Piston & 4200 &
Obtain wood, cobblestone, iron, and redstone, then craft a piston. \\
H04 & Lead & 4200 &
Obtain string and slime, using combat or block conversion if needed, and craft a lead. \\
H05 & Powered Rail & 6000 &
Obtain wood and redstone, mine and smelt gold, and craft powered rails. \\
H06 & Bow & 3600 &
Obtain string and wood, make sticks, and craft a bow. \\
H07 & Fishing Rod & 3600 &
Obtain string and wood and craft a fishing rod. \\
H08 & Jukebox & 3800 &
Obtain a diamond and enough wood to craft a jukebox. \\
H09 & Dispenser & 5600 &
Obtain or craft a bow, gather cobblestone and redstone, and craft a dispenser. \\
H10 & Crossbow & 5600 &
Obtain string, iron, and wood, then craft a tripwire hook and use it to make a crossbow. \\
\bottomrule
\end{tabularx}
\end{minipage}\par

\clearpage
\section{Task-Specific Success Rates}
\label{app:task-specific-success-rates}
We evaluate each method on 32 matched starting configurations per Minecraft task, with the same episode interaction limits. Tier and overall summaries use the unweighted mean and population standard deviation across task success rates.

\noindent\begin{minipage}{\linewidth}
\captionof{table}{Minecraft test success (\%) by difficulty tier. The baselines use the shared STEVE-1 initialization. The two CoGrow variants refine the skill tree with or without controller updates. Bold and underlined entries mark the best and second-best results per task, including ties. Task M06 requires both wool and wood for the white bed. Full objectives appear in Table~\ref{tab:minecraft-tasks}.}
\label{tab:task-specific-minecraft}
\centering
\fontsize{8}{9.2}\selectfont
\setlength{\tabcolsep}{1.0pt}
\renewcommand{\arraystretch}{1.0}
\begin{tabularx}{\linewidth}{@{}>{\raggedright\arraybackslash}p{.14\linewidth}*{10}{>{\centering\arraybackslash}X}@{}}
\toprule
\textit{Simple tasks} & \shortstack{S01\\Crafting\\table} & \shortstack{S02\\Red\\wool} & \shortstack{S03\\Torch\\\vphantom{g}} & \shortstack{S04\\Lever\\\vphantom{g}} & \shortstack{S05\\Pumpkin\\pie} & \shortstack{S06\\Painting\\\vphantom{g}} & \shortstack{S07\\Bread\\\vphantom{g}} & \shortstack{S08\\Bucket\\\vphantom{g}} & \shortstack{S09\\Iron\\nugget} & \shortstack{S10\\Red\\carpet} \\
\midrule
\rowcolor[HTML]{E1EAFF}\multicolumn{11}{l}{Baselines} \\
GPT-5.6 & 65.6 & 6.3 & 12.5 & 0.0 & 25.0 & 25.0 & 34.4 & 6.3 & 3.1 & 18.8 \\
Reflexion & 53.1 & 90.6 & \textbf{100.0} & \underline{96.9} & 90.6 & 87.5 & 84.4 & \textbf{84.4} & 28.1 & \textbf{90.6} \\
Plan4MC & 75.0 & 78.1 & \underline{96.9} & \underline{96.9} & 93.8 & 75.0 & 90.6 & \textbf{84.4} & \underline{90.6} & 65.6 \\
DEPS & 75.0 & \underline{96.9} & \underline{96.9} & \textbf{100.0} & \underline{96.9} & 81.3 & 75.0 & \textbf{84.4} & 68.8 & 68.8 \\
Optimus-1 & 62.5 & 78.1 & \underline{96.9} & \underline{96.9} & 93.8 & \underline{93.8} & 75.0 & 50.0 & 46.9 & 81.3 \\
JARVIS-1 & 81.3 & 84.4 & \textbf{100.0} & \textbf{100.0} & \textbf{100.0} & \textbf{100.0} & 75.0 & \underline{81.3} & 65.6 & 68.8 \\
XENON & 87.5 & 90.6 & \underline{96.9} & \underline{96.9} & 93.8 & \textbf{100.0} & \underline{93.8} & \textbf{84.4} & 68.8 & 71.9 \\
BAR-static & 65.6 & 62.5 & \textbf{100.0} & 75.0 & 46.9 & 90.6 & 78.1 & \textbf{84.4} & 71.9 & \underline{87.5} \\
PSN & 65.6 & 71.9 & \underline{96.9} & \textbf{100.0} & 87.5 & 75.0 & 81.3 & 78.1 & 81.3 & 56.3 \\
MineEvolve & 81.3 & 90.6 & \underline{96.9} & \underline{96.9} & 90.6 & 87.5 & 84.4 & 75.0 & 84.4 & \textbf{90.6} \\
\rowcolor[HTML]{FEF1F1}\multicolumn{11}{l}{Ours} \\
CoGrow w/o RL & \underline{93.8} & \underline{96.9} & \textbf{100.0} & \underline{96.9} & \underline{96.9} & \underline{93.8} & \textbf{96.9} & \textbf{84.4} & \underline{90.6} & \textbf{90.6} \\
CoGrow w/ RL & \textbf{96.9} & \textbf{100.0} & \underline{96.9} & \textbf{100.0} & \underline{96.9} & \underline{93.8} & 90.6 & \textbf{84.4} & \textbf{96.9} & \textbf{90.6} \\
\bottomrule
\end{tabularx}
\par\smallskip
\begin{tabularx}{\linewidth}{@{}>{\raggedright\arraybackslash}p{.14\linewidth}*{3}{>{\centering\arraybackslash}X}*{2}{>{\hsize=.91\hsize\linewidth=\hsize\centering\arraybackslash}X}>{\centering\arraybackslash}X>{\hsize=1.18\hsize\linewidth=\hsize\centering\arraybackslash}X*{3}{>{\centering\arraybackslash}X}@{}}
\toprule
\textit{Medium tasks} & \shortstack{M01\\White\\bed} & \shortstack{M02\\Redstone\\torch} & \shortstack{M03\\Item\\frame} & \shortstack{M04\\Book\\\vphantom{g}} & \shortstack{M05\\Shield\\\vphantom{g}} & \shortstack{M06\\White\\bed} & \shortstack{M07\\Cartography\\table} & \shortstack{M08\\Tripwire\\hook} & \shortstack{M09\\Loom\\\vphantom{g}} & \shortstack{M10\\White\\banner} \\
\midrule
\rowcolor[HTML]{E1EAFF}\multicolumn{11}{l}{Baselines} \\
GPT-5.6 & 15.6 & 0.0 & 21.9 & 3.1 & 0.0 & 15.6 & 9.4 & 15.6 & 15.6 & 9.4 \\
Reflexion & 53.1 & 50.0 & 81.3 & 15.6 & 28.1 & 25.0 & 37.5 & 37.5 & \textbf{46.9} & 0.0 \\
Plan4MC & 50.0 & 62.5 & 78.1 & \underline{31.3} & 28.1 & 18.8 & 31.3 & 37.5 & 15.6 & 15.6 \\
DEPS & \underline{59.4} & 53.1 & 75.0 & \textbf{37.5} & 28.1 & 0.0 & 43.8 & 53.1 & 34.4 & 18.8 \\
Optimus-1 & \textbf{62.5} & 59.4 & 34.4 & 9.4 & 21.9 & 21.9 & 37.5 & 50.0 & 28.1 & \textbf{31.3} \\
JARVIS-1 & 56.3 & 62.5 & 56.3 & 28.1 & 28.1 & \textbf{34.4} & 40.6 & 0.0 & 28.1 & \underline{25.0} \\
XENON & 50.0 & 62.5 & \underline{90.6} & 21.9 & 31.3 & \underline{31.3} & \underline{53.1} & 43.8 & 34.4 & 18.8 \\
BAR-static & 50.0 & 53.1 & 75.0 & 3.1 & \underline{46.9} & 18.8 & 12.5 & 31.3 & 31.3 & 18.8 \\
PSN & 56.3 & 50.0 & 56.3 & 21.9 & 34.4 & 9.4 & 40.6 & 46.9 & 37.5 & 0.0 \\
MineEvolve & 53.1 & 50.0 & 68.8 & 21.9 & 43.8 & 12.5 & 37.5 & 62.5 & \textbf{46.9} & 15.6 \\
\rowcolor[HTML]{FEF1F1}\multicolumn{11}{l}{Ours} \\
CoGrow w/o RL & \underline{59.4} & \underline{68.8} & 78.1 & 21.9 & 34.4 & 15.6 & 28.1 & \underline{68.8} & 18.8 & 21.9 \\
CoGrow w/ RL & \underline{59.4} & \textbf{75.0} & \textbf{100.0} & 12.5 & \textbf{62.5} & 21.9 & \textbf{59.4} & \textbf{75.0} & \underline{43.8} & 21.9 \\
\bottomrule
\end{tabularx}
\par\smallskip
\begin{tabularx}{\linewidth}{@{}>{\raggedright\arraybackslash}p{.14\linewidth}*{10}{>{\centering\arraybackslash}X}@{}}
\toprule
\textit{Hard tasks} & \shortstack{H01\\Lantern\\\vphantom{g}} & \shortstack{H02\\Bookshelf\\\vphantom{g}} & \shortstack{H03\\Piston\\\vphantom{g}} & \shortstack{H04\\Lead\\\vphantom{g}} & \shortstack{H05\\Powered\\rail} & \shortstack{H06\\Bow\\\vphantom{g}} & \shortstack{H07\\Fishing\\rod} & \shortstack{H08\\Jukebox\\\vphantom{g}} & \shortstack{H09\\Dispenser\\\vphantom{g}} & \shortstack{H10\\Crossbow\\\vphantom{g}} \\
\midrule
\rowcolor[HTML]{E1EAFF}\multicolumn{11}{l}{Baselines} \\
GPT-5.6 & 0.0 & 9.4 & 0.0 & 3.1 & 0.0 & 6.3 & 12.5 & 0.0 & 0.0 & 0.0 \\
Reflexion & 0.0 & \underline{46.9} & 0.0 & \textbf{31.3} & 3.1 & 12.5 & 31.3 & 0.0 & 12.5 & 25.0 \\
Plan4MC & 31.3 & \underline{46.9} & \underline{18.8} & 25.0 & 9.4 & 15.6 & 9.4 & 31.3 & 21.9 & 15.6 \\
DEPS & 0.0 & 43.8 & 0.0 & \textbf{31.3} & 0.0 & 15.6 & \underline{34.4} & 0.0 & 12.5 & 25.0 \\
Optimus-1 & 0.0 & \underline{46.9} & 0.0 & \textbf{31.3} & 0.0 & 21.9 & \textbf{43.8} & 15.6 & \textbf{28.1} & \underline{31.3} \\
JARVIS-1 & 3.1 & 18.8 & 0.0 & 0.0 & 3.1 & \underline{25.0} & 21.9 & 21.9 & 0.0 & \underline{31.3} \\
XENON & 12.5 & \textbf{59.4} & 12.5 & 25.0 & 0.0 & \textbf{37.5} & 25.0 & 37.5 & 15.6 & \textbf{43.8} \\
BAR-static & 9.4 & 15.6 & 12.5 & \underline{28.1} & \textbf{18.8} & 12.5 & 25.0 & 0.0 & 18.8 & 25.0 \\
PSN & \textbf{71.9} & 28.1 & 9.4 & 25.0 & 6.3 & 18.8 & 18.8 & 25.0 & 6.3 & 18.8 \\
MineEvolve & 59.4 & \underline{46.9} & \textbf{28.1} & 25.0 & 6.3 & \underline{25.0} & 28.1 & 34.4 & 21.9 & \textbf{43.8} \\
\rowcolor[HTML]{FEF1F1}\multicolumn{11}{l}{Ours} \\
CoGrow w/o RL & 34.4 & 37.5 & 0.0 & \textbf{31.3} & \underline{15.6} & 15.6 & 3.1 & \underline{43.8} & \textbf{28.1} & 18.8 \\
CoGrow w/ RL & \underline{62.5} & 37.5 & 6.3 & 25.0 & 12.5 & 18.8 & 6.3 & \textbf{65.6} & \underline{25.0} & 21.9 \\
\bottomrule
\end{tabularx}
\end{minipage}

\end{document}